\documentclass{article}

\usepackage[OT1]{fontenc}
\usepackage{iclr2027_conference,times}

\usepackage{amsmath,amsfonts,bm}

\def\eqref#1{equation~\ref{#1}}

\def\1{\bm{1}}

\DeclareMathAlphabet{\mathsfit}{\encodingdefault}{\sfdefault}{m}{sl}
\SetMathAlphabet{\mathsfit}{bold}{\encodingdefault}{\sfdefault}{bx}{n}

\usepackage{url}
\usepackage{graphicx}
\usepackage{amssymb}
\usepackage{booktabs}
\usepackage{algorithm}
\usepackage{algpseudocode}
\usepackage{needspace}
\usepackage{hyperref}

\title{TRACS: Combining LLM-Generated Plan Trajectories with Classical Search for Numeric Planning}

\author{%
  Chen Xu\textsuperscript{1,2}\quad
  Wenle Jiang\textsuperscript{3}\quad
  Hankz Hankui Zhuo\textsuperscript{1,2}\thanks{Corresponding author.}\\[3pt]
  \normalfont\textsuperscript{1}\,National Key Laboratory for Novel Software Technology, Nanjing University, China\\
  \normalfont\textsuperscript{2}\,School of Artificial Intelligence, Nanjing University, China\\
  \normalfont\textsuperscript{3}\,ByteDance\\[2pt]
  \normalfont\small
  \href{mailto:chen_xu@smail.nju.edu.cn}{\texttt{chen\char95{}xu@smail.nju.edu.cn}}\quad
  \href{mailto:g1599768366@gmail.com}{\texttt{g1599768366@gmail.com}}\quad
  \href{mailto:hankz@nju.edu.cn}{\texttt{hankz@nju.edu.cn}}%
}
\iclrfinalcopy
\hypersetup{
  hidelinks,
  pdftitle={TRACS: Combining LLM-Generated Plan Trajectories with Classical Search for Numeric Planning},
  pdfauthor={Chen Xu, Wenle Jiang, Hankz Hankui Zhuo}
}

\begin{document}

\maketitle
\lhead{Preprint}

\begin{abstract}
Numeric planning requires long-horizon reasoning under logical and numerical
constraints. Advances in model architecture and increases in model scale have
strengthened the planning capabilities of frontier large language models (LLMs),
but a single inapplicable action can invalidate an entire generated plan. We
introduce \textbf{TRACS}, a solver-centered hybrid that
exploits LLM planning capability without requiring the model to solve each
problem independently. Stagnation signals trigger occasional requests for LLM
continuations from selected states. Symbolic replay retains valid prefixes for
integration into native eager or lazy search. Symbolic validation preserves
plan validity, while bounded intervention preserves the backbone's conditional
completeness. We instantiate
TRACS with a 9B proposer trained on solver-verified residual continuations using
supervised fine-tuning followed by policy optimization, rewarding executable
progress and penalizing state revisits.
Across \textsc{Depots-Num} and \textsc{ZenoTravel-Num}, the lazy-search variant
of TRACS achieves full coverage and substantially improves solution quality
over native planners under the reported deployments.
\end{abstract}

\section{Introduction}
\label{sec:introduction}

Numeric planning requires generating long action sequences that satisfy logical
and numerical constraints \citep{ghallab2004automatedplanning,foxlong2003pddl21}.
Although advances in architecture and scale have strengthened the planning
capabilities of frontier large language models (LLMs)
\citep{correa2025frontier}, these models remain unreliable as end-to-end
planners: a single inapplicable action can invalidate an entire plan
\citep{goebel2025llmreplace,huang2025chasing}.
Classical planners ensure plan validity through symbolic checks, but their
efficiency depends on heuristic quality: weak guidance can lead to extensive search
\citep{hoffmann2003metricff,kuroiwa2022linearlmcut,scala2020searchguidance}.
Some approaches using learned heuristics or LLMs also incur inference overhead
from frequent model calls
\citep{chen2024goose,borelli2026numericgnn,zhou2024lats}.

\begin{figure*}[t]
    \centering
    \includegraphics[width=\textwidth]
        {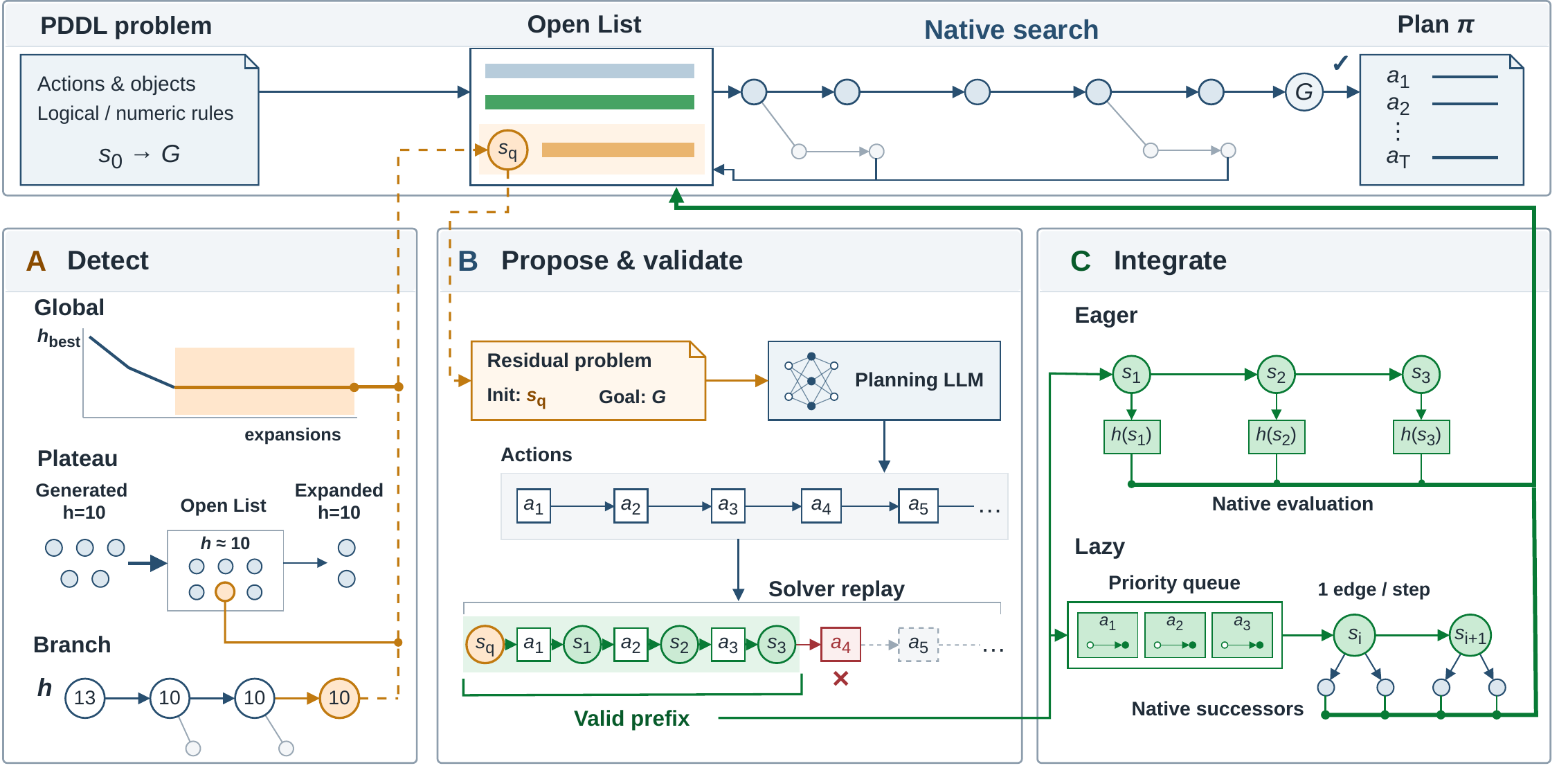}
    \caption{
        TRACS runtime overview. \textbf{Top:} PDDL input, native search, and plan
        output. \textbf{A:} Stagnation signals select a query state $s_q$ for
        sparse intervention (orange). \textbf{B:} The LLM proposes actions for the residual problem;
        replay retains a valid prefix. \textbf{C:} Eager or lazy adapters
        integrate validated guidance (green). Native search continues while
        LLM responses are pending.
    }
    \label{fig:tracs-workflow}
\end{figure*}

The challenge lies in harnessing delayed, potentially incomplete or invalid LLM trajectories to 
improve search while preserving plan validity and the underlying planner's completeness guarantees.
We introduce \textbf{TRACS}---\textbf{TR}ajectory-\textbf{A}ugmented
\textbf{C}lassical \textbf{S}earch---to guide native search
with sparse LLM-generated trajectories. Figure~\ref{fig:tracs-workflow}
summarizes how three components assist search: \textbf{(A)} three inexpensive
stagnation signals at different levels identify a query state $s_q$ for sparse
intervention; \textbf{(B)} $s_q$ becomes the initial state of a residual problem,
for which the LLM proposes a multi-step continuation toward the goal and
symbolic replay retains its valid prefix;
\textbf{(C)} an eager or lazy adapter integrates the validated trajectory into
native search as additional guidance. The planner continues searching while
generation is pending. Both complete residual solutions and valid partial
continuations can contribute to search. Our focus on numeric planning targets
the additional difficulty of numerical constraints; the framework also applies
to purely propositional planning.

Training for this search-assistance role requires learning from complete
solutions and drawing optimization signals from partial progress when the former
are unavailable, while discouraging reward hacking. We construct a dataset and train a 9B proposer through a
two-stage pipeline of supervised fine-tuning (SFT) followed by group-based
policy optimization. Experiments show marked gains in solution coverage,
plan quality, and matched-quality search effort on difficult instances.

Our main contributions are as follows. \textbf{(1) Search integration.} 
We propose an asynchronous framework that integrates continuations from 
sparse LLM calls into native eager and lazy search, improving search 
performance while preserving plan validity and conditional completeness.
\textbf{(2) Proposer training.} We develop a training pipeline for this
search-assistance role that rewards goal attainment and usable partial progress
while discouraging reward hacking, without domain-specific reward rules.
Experiments show improved continuation generation and provide evidence of
within-domain scale generalization.

\section{Related Work}
\label{sec:related-work}

\subsection{Classical Search and Macro-Actions}

Classical planners use heuristics to prioritize symbolic state-space search
\citep{hoffmann2001ff,helmert2006fastdownward}. Numeric planning methods include
subgoaling and interval relaxations \citep{scala2020subgoaling,aldinger2017interval},
LM-cut and operator-counting heuristics \citep{kuroiwa2021numericlmcut}, and
numeric pattern databases \citep{gnad2025numericpdb,fritzsche2026infinitepdb}.
Lazy evaluation offers another way to improve numeric search
\citep{scala2025lazysearch}. These methods provide the symbolic search
foundations for TRACS.

Macro-actions offer guidance by reusing action sequences.
Marvin learns plateau-escaping macros online from paths found during search
and reuses them on later plateaus \citep{coles2007marvin}; temporal macro-events
are extracted from valid plans \citep{lafarciola2025macroevents}.
TRACS instead generates candidate sequences with an LLM conditioned on the
current residual problem.

\subsection{End-to-End LLM Planning and Training}

PlanGPT learns from solved planning instances \citep{rossetti2024plangpt},
while PDDL-Instruct uses logical reasoning traces for instruction tuning
\citep{verma2025pddlinstruct}. SafeGen-LLM combines SFT with verifier-grounded
GRPO for safety-aware planning, including progress rewards for incomplete
plans \citep{fan2026safegen}. These approaches ultimately require the LLM
to produce a complete, valid plan, even when partial execution informs
training or verification feedback guides revision. TRACS relaxes this requirement
by using the LLM as a proposer: solving the residual problem is desirable,
but an executable prefix of an incomplete proposal can also assist search.

\subsection{Learned Guidance and LLM Integration}

Learned heuristics use neural models to evaluate states
\citep{ferber2022neuralheuristics,chen2024goose,borelli2026numericgnn}.
RAP, LATS, and SayCanPay rely on model-generated candidates for search
expansion \citep{hao2023rap,zhou2024lats,hazra2024saycanpay}.
TRACS instead requests trajectory continuations sparsely and asynchronously,
while native symbolic search continues during inference.

Other hybrids connect LLMs to planning through symbolic problem and
world-model construction \citep{liu2023llmp,guan2023worldmodels}, or through
proposal refinement using external feedback
\citep{kambhampati2024llmmodulo,gonzalezpumariega2024queryefficient}.
Generated plans can also provide a search structure: Tree-Planner organizes
sampled plans into an action tree \citep{hu2024treeplanner}, while VOLTS combines
symbolic action validation with branching during decoding \citep{massad2026volts}.
\citet{silver2022pddl} initialize the search frontier with states reached by
LLM-generated plan prefixes. TRACS instead selects query states adaptively
as search progresses.

\section{Preliminaries}
\label{sec:preliminaries}

\subsection{Numeric Planning and Residual Problems}

A numeric planning problem is
$\mathcal{P}=\langle F,X,A,s_0,G\rangle$, where $F$ and $X$ are finite sets of
propositional and numeric variables, $A$ is the action set, $s_0$ is the initial
state, and $G$ is the goal. A state $s=(s_F,s_X)$ assigns Boolean values to $F$
and real values to $X$. Each action $a\in A$ has preconditions and effects.
The effects specify changes to the truth values of propositions and the values
of numeric variables; $\gamma(s,a)$ denotes the resulting state when
$s\models\operatorname{pre}(a)$.

For a sequence $\pi=(a_1,\ldots,a_T)$, the prefix
$\pi_{1:k}=(a_1,\ldots,a_k)$ is \emph{valid} from $s_0$ if every transition
$s_t=\gamma(s_{t-1},a_t)$ is defined for $1\leq t\leq k$. The complete sequence
is a \emph{valid plan} if all $T$ transitions are defined and $s_T\models G$.
The same definitions apply when execution starts from an intermediate state.
The key insight behind TRACS is that even a valid prefix that does not reach
the goal can advance search to a state farther along an executable trajectory,
from which the planner can continue.

The remaining task from a reachable state $s$ is the \emph{residual problem} 
$\mathcal{P}_s=\langle F,X,A,s,G\rangle$, where $s\in\mathcal{S}_R$ and
$\mathcal{S}_R$ denotes the states reachable from $s_0$. Only the initial state
changes. A solution to $\mathcal{P}_s$ appended to a valid prefix ending at
$s$ yields a valid plan for the original problem.

\subsection{Heuristic State-Space Search}

Both eager and lazy search maintain an Open list of pending candidates and a
Closed set of expanded states. Candidates are ranked using heuristic estimates
$h(s)$ of remaining cost, optionally combined with accumulated path cost $g(s)$.
Search repeatedly selects a candidate and obtains its state. Duplicate checks
and pruning filter candidates during generation or selection. If a retained
state satisfies the goal, predecessor pointers reconstruct the plan; otherwise,
it is marked Closed and expanded through applicable actions, adding eligible
candidates to Open.

\textbf{Eager search} constructs successor states and checks for duplicates
before evaluating eligible successors and inserting them into Open. Each entry therefore refers to a
state with its own heuristic value and recorded predecessor.
\textbf{Lazy search} instead inserts predecessor--action edges $(s,a)$, using
the parent's $h(s)$ as the heuristic component of their priority. When an edge
is selected, the planner constructs $s'=\gamma(s,a)$, checks for duplicates,
and computes $h(s')$ if the state remains eligible for expansion.
These differences motivate the distinct plateau signals in
Section~\ref{sec:triggering} and integration adapters in
Section~\ref{sec:validation-reinsertion}.

\section{Our TRACS Approach}
\label{sec:method}

\subsection{Stagnation Detection (A)}
\label{sec:triggering}

Since the best states for LLM intervention cannot be directly identified in advance, TRACS uses three inexpensive stagnation signals as proxies: global lack of improvement,
persistent heuristic plateaus, and stalled branches
(Figure~\ref{fig:tracs-workflow}). Global and branch stagnation suggest limited
heuristic progress, while plateaus suggest weak discrimination among states
with similar $h$ values; these conditions motivate additional guidance.
A shared cooldown and request limits keep queries sparse.
Detection intervals count ordinary base-search expansions, excluding
LLM-origin rollout steps; evaluated rollout states may still update the best
observed $h$. Plateau detection assigns each evaluated state to bucket
$b=\operatorname{round}(h(s))$. We use separate plateau detectors for eager and lazy search.

\paragraph{Eager state-frontier plateau.}
For bucket $b$, let $O_b$ and $E_b$ count states generated into and expanded
from that bucket within one counting window. Define
\begin{equation}
    \rho^{\mathrm{eager}}_b=\frac{O_b}{\max(E_b,1)},
    \qquad
    G^{\mathrm{eager}}_b=\max(O_b-E_b,0).
    \label{eq:eager-plateau}
\end{equation}
A bucket qualifies when $E_b\geq n_{\mathrm{e}}$,
$\rho^{\mathrm{eager}}_b\geq\tau_\rho$, and
$G^{\mathrm{eager}}_b\geq\tau_G$, and becomes active after
$K_{\mathrm{e}}$ consecutive qualifying windows. This detects buckets where
generation persistently outpaces expansion. When a query is
permitted, TRACS samples an unexpanded state from an active bucket.

\paragraph{Lazy expansion-stream plateau.}
For expansion window $\mathcal{W}_t$, let $N_b^{(t)}$ count native evaluated
states in bucket $b$. Define
\begin{equation}
\operatorname{active}_t(b)\Longleftrightarrow
 \bigwedge_{j=0}^{K_{\mathrm{lazy}}-1}\left[
 N_b^{(t-j)}\!\geq n_{\min}\ \land\
 \frac{N_b^{(t-j)}}{|\mathcal{W}_{t-j}|}\!\geq\alpha\right].
\label{eq:lazy-plateau}
\end{equation}
This detects sustained concentration of native evaluations within a heuristic
bucket. The next native expansion in the selected active bucket supplies the
query state. Excluding LLM-origin rollouts prevents a proposal from generating
its own plateau evidence.

\paragraph{Branch and global stagnation.}
At fixed expansion intervals, the branch detector follows $d$ parent pointers
from the current evaluated state $s$ to an ancestor $a_d(s)$. It fires when
$h(s)\geq h(a_d(s))$. The global detector counts eligible expansions since
the best observed $h$ last improved; it fires at a configured interval and
rearms upon improvement. Both query the current evaluated state.

If several signals qualify, TRACS selects a request in the order
plateau $>$ global $>$ branch. A candidate produces a request only when the
shared cooldown, state deduplication, pending-request limit, and the budget of
$B$ state-level requests per native search phase permit it.
Appendix~\ref{app:runtime-algorithm} gives the full selection and bookkeeping
algorithm.

\subsection{Trajectory Proposal and Validation (B)}
\label{sec:proposal-validation}

From the state $s_q$ selected by A, TRACS generates and validates continuations
for $\mathcal{P}_{s_q}$. The prompt uses Python-style documentation of the
action signatures, logical and numeric preconditions and
effects, objects, current state, and goal. The response contains a reasoning
trace followed by a code block of grounded action calls;
Appendix~\ref{app:prompt-example} illustrates the format used for training and
inference.
A single state-level request samples $K$ independent continuations from this
residual problem to reduce the impact of generation variability on overall
search performance. Requests are asynchronous: the planner continues searching
while generation is in progress, and responses remain tied to the recorded $s_q$.

TRACS parses the code block and maps its calls to grounded actions in the
domain. The planner independently replays each candidate from $s_q$ using its
symbolic transition model. Replay stops before an unrecognized or inapplicable
action. The retained action sequence and its replayed states supply the input
to the integration adapter in Section~\ref{sec:validation-reinsertion}; empty
prefixes are discarded. Appendix~\ref{app:runtime-algorithm} gives further
replay and asynchronous request-handling details.

\subsection{Integration into Native Search (C)}
\label{sec:validation-reinsertion}

Validation determines which actions are executable; integration determines how
they guide native search. \textbf{Eager integration.} For each state along the
validated trajectory from Section~\ref{sec:proposal-validation}, TRACS computes
its heuristic value $h$, records its parent pointer and incoming action, and
inserts it into Open after native duplicate and other checks. The inserted states
therefore have the same representation as those generated by native search.
\textbf{Lazy integration.} Lazy Open stores state--action pairs whose successors
await construction and evaluation. TRACS therefore uses a high-priority queue
to favor the LLM-proposed actions for directed expansion through the planner's
native lazy expansion procedure. When the queue empties,
selection resumes from the base Open list.

Both methods supply additional guidance to native search through Open or the
high-priority queue, including intermediate states along the proposed trajectories.
For illustration, suppose a solution to a residual problem starts with
10 crate-rearrangement actions during which $h$ remains 10. If many alternative
arrangements share this value, the heuristic offers little guidance. A validated
15-action proposal reaching $h=5$ or the goal can expose an exit before ordinary
search discovers it: eager integration inserts eligible states into Open,
whereas lazy integration prioritizes the action sequence. Even a 5-action
prefix ending at a new state with $h=10$ can advance exploration along this
route, providing a continuation point within the plateau. Across all candidates
from one state-level request, at most
$H$ validated transitions are integrated. The planner retains ordinary
successor generation and existing search branches; only native expansion marks
a state Closed.

\subsection{Training the LLM Proposer}
\label{sec:training}
\label{sec:training-data}

\paragraph{Dataset construction.}
For offline training of the proposer, we construct residual problems from
solver-verified solutions. For each solution $\pi=(x_1,\ldots,x_n)$ to a problem $\mathcal{P}_{s_0}$, we uniformly sample
at most $p$ of its $n-1$ interior cut positions, subject to a minimum spacing
between cuts. For each sampled position $m$, we replay the prefix from $s_0$:
\begin{equation}
    s_i=\gamma(s_{i-1},x_i),\quad i=1,\ldots,m,
    \qquad
    y_m=(x_{m+1},\ldots,x_n).
    \label{eq:dataset-splitting}
\end{equation}
The intermediate state $s_m$ serves as the initial state of the residual
problem $\mathcal{P}_{s_m}$, with $y_m$ as its corresponding solution. We use
DeepSeek-V4-Pro \citep{deepseekai2026v4} as a teacher model to generate a
reasoning trace for this problem--solution pair while keeping the actions in
$y_m$ unchanged.

Collecting verified continuations for stagnation-triggered queries would require
additional runs for each backbone and heuristic and solving the resulting
residual problems. We instead sample states along solver-verified solution
paths, obtaining varied residual problems with valid continuation labels.
Although this does not guarantee distribution matching, the trained proposers
produce usable continuations on actual search-time queries and, within TRACS,
improve coverage and quality ($Q$) while reducing matched-quality expansions
(Table~\ref{tab:ablations}(b)).

\paragraph{Supervised fine-tuning.}
SFT teaches the reasoning--action format and solver-derived continuations.
Errors in a few critical tokens can invalidate a sequence: for example,
\texttt{crate0} and \texttt{crate8} refer to different objects. We upweight
numerical object identifiers and arguments in the action block. For prompt $x$,
target tokens $y=(y_1,\ldots,y_L)$, and critical-token positions $\mathcal{C}$,
\begin{equation}
\mathcal{L}_{\mathrm{SFT}}
=-\frac{\sum_{t=1}^{L}w_t\log\pi_\theta(y_t\mid x,y_{<t})}
        {\sum_{t=1}^{L}w_t},
\qquad
w_t=\begin{cases}\lambda,&t\in\mathcal{C},\\1,&t\notin\mathcal{C},\end{cases}
\quad \lambda>1.
\label{eq:sft-loss}
\end{equation}
Subsequent policy optimization starts from the SFT checkpoint, using symbolic
replay to score newly sampled continuations for both goal attainment and usable
partial progress.

\paragraph{Policy optimization.}
For each residual problem, GRPO samples a group of responses, normalizes their
rewards into relative advantages, and optimizes a clipped policy objective
\citep{shao2024deepseekmath}. We use DAPO \citep{yu2025dapo}, which adds
decoupled clipping, token-level loss, and dynamic resampling of zero-variance
groups. Reward design must address two issues.
\emph{(i) Missing learning signals.} On difficult problems, goal-only rewards
can assign the same failure reward to every response in a group, yielding zero
relative advantages despite differences in partial progress. SafeGen-LLM uses
verifier-derived progress rewards to alleviate this issue.
\emph{(ii) Reward hacking.} Such partial rewards can, however, favor
easy-to-find, legal actions that inflate reward without helping search, as when
raw executable length credits unproductive cycles.
Appendix~\ref{app:legacy-grpo} gives concrete examples of both failure modes.

\paragraph{Reward construction.}
We combine goal attainment, effective executable length, and bounded heuristic
progress. Length provides a signal when $h$ is flat,
while heuristic progress adds information when $h$ is informative. These remain
proxies for search benefit: measuring actual savings would require additional
planner runs with and without each proposal.
For a sampled trajectory $\tau$, replay yields $L$ executable actions and
states $(s_0,\ldots,s_L)$, with $s_0$ denoting the query state.
$L_{\mathrm{eff}}$ counts executable actions after excluding cyclic and
repeated actions (Appendix~\ref{app:proposer-training}); $C$ denotes plan cost
for a successful trajectory. Non-goal responses need at least $L_{\min}$
effective actions for partial credit; shorter responses receive $r_{\mathrm{fail}}$.
We assign
\begin{equation}
R(\tau)=
\begin{cases}
R_{\mathrm{goal}}(C), & s_L\models G,\\
\max\!\left(r_{\mathrm{floor}},R_{\mathrm{len}}+R_h-P_{\mathrm{loop}}
-P_{\mathrm{invalid}}\right),
& s_L\not\models G,\ L_{\mathrm{eff}}\geq L_{\min},\\
r_{\mathrm{fail}}, & \text{otherwise},
\end{cases}
\label{eq:solver-grounded-reward}
\end{equation}
Let $h_0=h(s_0)$ and $h_{\mathrm{best}}=\min_{0\leq i\leq L}h(s_i)$. Then
\begin{equation}
\begin{aligned}
R_{\mathrm{len}}
&=w_{\mathrm{len}}
\frac{\log\!\left(1+\min\{(L_{\mathrm{eff}}-L_{\min})_+,
L_{\mathrm{cap}}-L_{\min}\}\right)}
{\log(1+L_{\mathrm{cap}}-L_{\min})},\\
R_h
&=w_{\mathrm{best}}\Delta_h(h_0,h_{\mathrm{best}})
+w_{\mathrm{final}}\Delta_h(h_0,h(s_L)).
\end{aligned}
\label{eq:reward-components}
\end{equation}
Here $(x)_+=\max(x,0)$ and
$\Delta_h(a,b)=\operatorname{clip}((a-b)/\max(|a|,\epsilon_h),0,1)$.
To address \emph{missing learning signals}, $r_{\mathrm{floor}}$ keeps usable
partial rewards above $r_{\mathrm{fail}}$, while differences in effective
length and heuristic progress can distinguish proposals even when none reaches
the goal. $R_{\mathrm{len}}$ grows logarithmically until
$L_{\mathrm{eff}}=L_{\mathrm{cap}}$; $R_h$ credits the best and final heuristic
progress and is zero when $h$ is unavailable.
DAPO additionally resamples remaining zero-variance groups.

To curb \emph{reward hacking}, $L_{\mathrm{eff}}$ excludes cyclic and repeated
actions, while $P_{\mathrm{loop}}$ penalizes cyclic positions. Canonical state
IDs detect revisits even when the action calls are distinct.
$R_{\mathrm{goal}}(C)$ remains higher than partial rewards and includes a bounded
lower-cost bonus. $P_{\mathrm{invalid}}$ penalizes generation, parsing, or replay
failure for non-goal responses; an executable sequence that misses the goal is
not invalid. Appendix~\ref{app:experimental-details} gives constants and
training settings.

\subsection{Plan Validity and Conditional Completeness}
\label{sec:completeness}

\paragraph{Property 1: Plan validity.}
Every plan returned by TRACS is executable from $s_0$ and reaches a state satisfying
$G$. LLM proposals may contain invalid actions, but TRACS validates
each proposed transition before admitting it to search. The native planner
also generates transitions according to the problem's symbolic rules. Once a
goal state is found, tracing parent pointers back to $s_0$ reconstructs a valid
plan because every transition along the path has been verified.

\paragraph{Property 2: Conditional completeness.}
Let $\mathcal{A}$ be a native search phase on $\mathcal{P}$. We retain
the assumptions underlying its completeness: finitely many reachable native
search states and duplicate/pruning rules that preserve solution reachability
under reordered expansion. With these native conditions retained, TRACS
preserves completeness through the integration rules in
Section~\ref{sec:validation-reinsertion} and bounded intervention: request
handling terminates, at most $B$ state-level requests are issued, and each
integrates at most $H$ transitions. The guarantee holds for every LLM response
sequence $\omega$:
\begin{equation}
\forall\omega,\quad
\operatorname{Complete}(\mathcal{A},\mathcal{P})
\Longrightarrow
\operatorname{Complete}(\operatorname{TRACS}(\mathcal{A};\omega),\mathcal{P}).
\label{eq:response-independent-completeness}
\end{equation}

\paragraph{Proof.}
At most $BH$ transitions are added, and request handling terminates, so
asynchronous intervention cannot
indefinitely delay ordinary search. TRACS retains ordinary Open entries;
only native expansion closes a state, preserving the successors required by
the native completeness argument. Under the stated duplicate/pruning conditions,
guidance changes expansion order without removing solution reachability.
On the finite native search-state set, the base search therefore still finds
a solution whenever one exists.
\hfill$\square$

This guarantees eventual solution discovery, not optimality or success within
a fixed resource budget. Appendix~\ref{app:completeness-comparison} details the
native assumptions and contrasts this guarantee with repeated end-to-end
generation; Section~\ref{sec:experiments} evaluates planning performance
and search effort.

\section{Experiments}
\label{sec:experiments}

\subsection{Experimental Setup}
\label{sec:experimental-setup}

\paragraph{Data.}
We evaluate on the standard IPC domains \textsc{Depots-Num} and
\textsc{ZenoTravel-Num} with native plan costs and four scales (10, 20, 30, and
40 entities per problem). For each domain, we generate approximately 1,000 solvable problems
at each of scales 10, 20, and 30, and approximately 250 at scale 40. We randomly
select 5\% of the resulting problem pool as the test set. From the remaining
problems, we derive about
6,000 residual subproblems per domain using the method in
Section~\ref{sec:training-data}. SFT uses these problems with their reference
responses; DAPO uses only the problem prompts from a random subset of about
4,000 problems per domain.

\paragraph{Planners and protocol.}
We configure eager search in NLM-CutPlan
\citep{kuroiwa2021numericlmcut,kuroiwa2022linearlmcut} and lazy search in
Count Downward \citep{scala2025lazysearch}, systems with IPC numeric-track wins
\citep{taitler2024ipc,ipc2026numeric}. Each native baseline uses its configured
anytime search; TRACS retains the same search settings. All solvers have a
search wall-clock limit of 1,800 seconds at scales 10--30 and 3,600 seconds at
scale 40. CPU deployments differ; configurations and measured search throughput
are documented in Appendices~\ref{app:paired-run-configuration}
and~\ref{app:search-throughput}. We use Qwen3.5-9B
\citep{qwen2026qwen35} as the TRACS proposer, trained separately per domain
with SFT and DAPO.

The end-to-end API baselines are Kimi K2.6, DeepSeek-V4.1-Flash, and GLM-4.7
\citep{moonshotai2026kimik26,deepseekai2026v41flash,zai2025glm47}. All use thinking mode. Each receives
three complete-plan attempts without additional fine-tuning, using the prompt
format in Section~\ref{sec:proposal-validation}. Symbolic validation only checks whether returned plans achieve the goal. They
assess direct planning capability without matching compute to TRACS.
Appendix~\ref{app:experimental-details} specifies the API, training, and runtime
settings.

\subsection{Main Results}
\label{sec:main-results}

We use three main metrics to assess TRACS's overall performance and algorithmic
benefits: \textbf{Coverage} is the fraction of problems solved within the
wall-clock limit, measuring solving success. \textbf{Quality score $Q$}
combines solving success and final plan quality at the same cutoff; higher
is better (Table~\ref{tab:main-results}). \textbf{Expansion reduction} measures
geometric-mean savings in native expansions needed to match the baseline's
best cost at a paired expansion cutoff, within each backbone and over instances
where both methods reach that cost (Table~\ref{tab:expansion-results}). It
assesses native search efficiency with reduced dependence on hardware speed;
counts exclude inference and integration overhead.
API Pass@$k$ counts problems solved within $k$ attempts
($k=1,3$). Detailed configurations and evaluation protocols appear in
Appendices~\ref{app:runtime-configuration} and~\ref{app:evaluation-protocols}.
Despite differing hardware deployments, Depots throughput diagnostics show
that TRACS achieves its gains with lower aggregate native-search throughput,
supporting their attribution to search guidance
(Appendix~\ref{app:search-throughput}).

\begin{table}[!htb]
    \caption{\textbf{Quality and coverage under the reported configurations.}
    Solver cells give $Q$/solved at wall-clock cutoffs;
    API cells give Pass@1/Pass@3 under attempt budgets. Columns show problem
    scale; $n$ denotes the number of test instances at each scale.
    Bold marks the highest solver $Q$.}
    \label{tab:main-results}
    \centering
    \fontsize{8}{10}\selectfont
    \setlength{\tabcolsep}{1.5pt}
    \begin{tabular*}{\textwidth}{@{\extracolsep{\fill}}lrrrrrrrr@{}}
        \toprule
        & \multicolumn{4}{c}{\textsc{Depots-Num}}
        & \multicolumn{4}{c}{\textsc{ZenoTravel-Num}} \\
        \cmidrule(lr){2-5}\cmidrule(lr){6-9}
        & \multicolumn{8}{c}{Problem scale} \\
        Method & 10 ($n$=48) & 20 ($n$=50) & 30 ($n$=50) & 40 ($n$=13)
                       & 10 ($n$=50) & 20 ($n$=50) & 30 ($n$=45) & 40 ($n$=15) \\
        \midrule
        Kimi K2.6 & 43/43 & 41/41 & 11/14 & 1/1 & 49/50 & 17/33 & 6/18 & 6/7 \\
        DeepSeek-V4.1-Flash & 43/48 & 43/48 & 30/40 & 6/8 & 50/50 & 40/49 & 30/39 & 12/14 \\
        GLM-4.7 & 41/47 & 32/44 & 9/17 & 1/1 & 50/50 & 43/50 & 28/37 & 2/7 \\
        \midrule
        NLM-CutPlan & 0.98/48 & 0.67/50 & 0.41/48 & 0.42/13 & 0.99/50 & 0.75/50 & 0.44/42 & 0.39/13\\
        TRACS--Eager & 0.98/48 & 0.67/50 & 0.42/49 & 0.38/11 & 0.99/50 & 0.76/50 & 0.45/43 & 0.40/13 \\
        \midrule
        Count Downward & \textbf{1.00/48} & 0.99/50 & 0.71/39 & 0.25/4 & \textbf{1.00/50} & 0.96/50 & 0.69/37 & 0.24/5 \\
        TRACS--Lazy & \textbf{1.00/48} & \textbf{0.99/50} & \textbf{0.93/50} & \textbf{1.00/13} & \textbf{1.00/50} & \textbf{0.98/50} & \textbf{0.99/45} & \textbf{1.00/15} \\
        \bottomrule
    \end{tabular*}
\end{table}

\begin{table}[!htb]
    \caption{\textbf{Geometric mean expansion reduction (\%) at paired expansion cutoffs.}
    Brackets give 95\% confidence intervals; $n$ is the number of matched
    problems. D and Z denote \textsc{Depots-Num} and \textsc{ZenoTravel-Num}.}
    \label{tab:expansion-results}
    \centering
    \footnotesize
    \setlength{\tabcolsep}{2pt}
    \begin{tabular*}{\textwidth}{@{\extracolsep{\fill}}lrrrr@{}}
        \toprule
        & \multicolumn{2}{c}{TRACS--Eager vs. NLM-CutPlan}
        & \multicolumn{2}{c}{TRACS--Lazy vs. Count Downward} \\
        \cmidrule(lr){2-3}\cmidrule(lr){4-5}
        Set & Reduction [95\% CI] & $n$ & Reduction [95\% CI] & $n$ \\
        \midrule
        D-10 & $0.00\;[0.00,\,0.00]$ & 48 & $0.00\;[0.00,\,0.00]$ & 48 \\
        D-20 & $0.50\;[-0.01,\,1.41]$ & 50 & $1.88\;[-0.02,\,4.53]$ & 50 \\
        D-30 & $0.18\;[-1.44,\,1.95]$ & 48 & $27.05\;[9.65,\,43.22]$ & 31 \\
        D-40 & $4.53\;[0.00,\,12.98]$ & 10 & $25.13\;[-0.22,\,48.31]$ & 4 \\
        \midrule
        Z-10 & $0.00\;[0.00,\,0.00]$ & 50 & $0.00\;[0.00,\,0.00]$ & 50 \\
        Z-20 & $0.00\;[0.00,\,0.00]$ & 50 & $1.10\;[1.04,\,2.19]$ & 50 \\
        Z-30 & $1.62\;[1.33,\,4.46]$ & 40 & $21.42\;[10.94,\,27.85]$ & 32 \\
        Z-40 & $4.11\;[1.17,\,5.67]$ & 11 & $25.10\;[7.43,\,44.78]$ & 4 \\
        \bottomrule
    \end{tabular*}
\end{table}

\paragraph{Results and analysis.}
TRACS--Lazy achieves the strongest overall performance across both domains,
with full coverage and the highest or tied-highest $Q$ at every tested scale
(Table~\ref{tab:main-results}). The native backbones exhibit a
coverage--quality tradeoff: eager search more reliably finds feasible plans
on difficult instances, whereas lazy search often returns lower-cost plans
when successful but leaves more problems unsolved. LLM guidance makes
TRACS--Lazy particularly effective at closing this coverage gap while further
improving plan quality. Table~\ref{tab:expansion-results} also shows fewer native
expansions at matched quality on harder instances, supporting the algorithmic benefits of TRACS's guidance.

Larger gains on difficult instances are consistent with greater
opportunities for intervention: easy searches can finish before LLM proposals
arrive, whereas longer searches allow proposals to expose additional
states. Hard lazy runs admit more states per request
(Table~\ref{tab:search-diagnostics}),
supporting this interpretation. Eager search may already have evaluated
proposed states before responses arrive, consistent with its lower
\emph{Inj./req.}\ and smaller, mixed gains. Overall, TRACS--Eager achieves
comparable or slightly better performance despite lower aggregate
native-search throughput (Appendix~\ref{app:search-throughput}). Seeded Depots
reruns retain the lazy variant's gains in coverage and $Q$
(Appendix~\ref{app:repeatability}).

\textbf{End-to-end LLM baselines.} Frontier LLMs often generate valid plans
without additional fine-tuning, yet still fail on instances solved by every
native configuration. This combination of planning ability and unreliable
completion motivates using their validated proposals within symbolic search.

\subsection{Ablations and Mechanism Analysis}
\label{sec:ablations}

To understand the sources and scope of TRACS's gains, we conduct three
complementary evaluations.

\noindent\textbf{(a) Proposer training} evaluations test whether SFT and DAPO improve goal
attainment and usable partial progress.
\textbf{Offline inference.} Offline comparisons use fixed prompts
and three attempts per problem: Goal@3 measures solving, Usable@3 and $L_{\mathrm{eff}}$
measure continuation usability and length, and TO/Loop track timeout/cycle
failures.
\textbf{Legacy GRPO.} Offline comparisons also include Legacy
GRPO, an earlier
recipe that leaves zero-gradient groups on hard problems and reward hacking
unaddressed (Appendix~\ref{app:legacy-grpo}).

\medskip
\noindent\textbf{(b) Search performance} ablations use the main experiments'
native search settings. Coverage, $Q$, and expansion reduction follow
Section~\ref{sec:main-results}. Usable/call is the mean number of executable
noncyclic prefixes per request.
\textbf{Window-random.} We select query states at random within eligible
windows under the same request budget to test the benefit of adaptive selection.
\textbf{One sample.} We sample one response per request to test the effect of
response variability on search.
\textbf{SFT-1100steps.} We use the SFT checkpoint to isolate the gains from
subsequent DAPO training.
\textbf{Partial only.} A partial-only control removes every LLM
response whose symbolic replay reaches the goal, testing whether gains persist
without complete residual solutions.
\textbf{Initial only.} Inspired by \citet{silver2022pddl}, we queue requests
from the original initial state at the start of each phase while search runs.
We match the adaptive sampling caps ($3 \times 10$ at scale 30 and
$3 \times 15$ at scale 40).

\medskip
\noindent\textbf{(c) Scale generalization.}
\textbf{Offline inference.} We test whether the final proposer still generates
usable continuations beyond its training scales. Goal@3 and Usable@3 measure
goal attainment and continuation usability, and H-best/H-end measure heuristic
improvement along prefixes and at their endpoints.
\textbf{Full search.} We use the scale-40 search settings for Count Downward
and TRACS--Lazy on scale-45 and scale-50 problems, applying the trained DAPO
proposer directly in TRACS--Lazy.

Table~\ref{tab:ablations} uses three \textsc{Depots-Num} problem sets:
(a) residual problems derived from the test set
(Section~\ref{sec:training-data}); (b) full test problems at scales 30--40;
and (c) newly generated, held-out full problems at scales 45 and 50, with
40 problems per scale for offline inference and 20 sampled from each pool
for full search. Appendix~\ref{app:ablation-protocols} details the protocols.

\begin{table}[!htb]
    \caption{\textbf{Proposer training, search performance, and scale generalization on \textsc{Depots-Num}.}
    Rates in (a) and (c) are percentages; $L_{\mathrm{eff}}$ is the mean effective
    prefix length in actions.
    Arrows show preferred directions; bold marks unrounded column bests in
    (a--b), including ties.}
    \label{tab:ablations}
    \centering
    \footnotesize
    \textbf{(a) Proposer training: improved goal attainment and continuation usability.}\par
    Goal@3 and Usable@3 measure how often three attempts solve a problem or
    yield a usable continuation.\par\smallskip
    \setlength{\tabcolsep}{1.7pt}
    \begin{tabular*}{\textwidth}{@{\extracolsep{\fill}}lrrrrrrrrrr@{}}
        \toprule
        & \multicolumn{5}{c}{Easy: scales 10--20 ($n=134$)}
        & \multicolumn{5}{c}{Hard: scales 30--40 ($n=185$)} \\
        \cmidrule(lr){2-6}\cmidrule(lr){7-11}
        Checkpoint & Goal@3 $\uparrow$ & Usable@3 $\uparrow$
        & $L_{\mathrm{eff}}$ $\uparrow$ & TO $\downarrow$ & Loop $\downarrow$
        & Goal@3 $\uparrow$ & Usable@3 $\uparrow$
        & $L_{\mathrm{eff}}$ $\uparrow$ & TO $\downarrow$ & Loop $\downarrow$ \\
        \midrule
        Qwen3.5-9B Base & 48.5 & 50.0 & 5.28 & 30.8 & \textbf{1.5}
             & 16.2 & 18.9 & 3.50 & 59.3 & 1.1 \\
        SFT-600steps & 53.7 & 60.4 & 7.7 & 16.8 & 2.2
                & 23.2 & 50.3 & 9.2 & 25.9 & 1.1 \\
        SFT-1100steps & 77.6 & \textbf{92.5} & 11.07 & \textbf{0.0} & 3.0
            & 33.0 & 85.4 & 16.02 & \textbf{0.0} & 1.3 \\
        DAPO-200steps & 78.4 & 89.6 & 11.04 & \textbf{0.0} & 1.7
                 & 39.5 & \textbf{86.5} & 17.21 & \textbf{0.0} & \textbf{0.9} \\
        DAPO (ours) & \textbf{82.1} & \textbf{92.5} & \textbf{11.46} & \textbf{0.0} & 1.7
                    & \textbf{47.0} & 85.9 & \textbf{17.79} & \textbf{0.0} & \textbf{0.9} \\
        \midrule
        Legacy GRPO & 61.2 & 70.9 & 8.67 & 9.2 & 4.5
                    & 8.1 & 22.7 & 5.99 & 22.2 & 2.0 \\
        \bottomrule
    \end{tabular*}

    \medskip
    \textbf{(b) Search performance: improved coverage and plan quality.}\par
    Coverage counts solved problems; $Q$ rewards both solving success and lower
    plan costs. Expansion reduction measures search savings at matched quality.\par\smallskip
    \begin{tabular*}{\textwidth}{@{\extracolsep{\fill}}lrrrrr@{}}
        \toprule
        Configuration & Samples & Coverage $\uparrow$ & $Q$ $\uparrow$
               & Usable/call $\uparrow$ & Exp. reduction $\uparrow$ \\
        \midrule
        Count Downward & -- & 43/63 & 0.61 & -- & 0.0\% \\
        Window-random + DAPO & 3 & 53/63 & 0.75 & 2.30 & 15.1\% \\
        Adaptive + DAPO & 1 & 50/63 & 0.69 & 0.76 & 13.4\% \\
        Adaptive + SFT-1100steps & 3 & \textbf{63/63} & 0.91 & 2.39 & \textbf{27.2\%} \\
        Adaptive + DAPO (partial only) & 3 & 62/63 & 0.84 & 1.91 & 12.8\% \\
        DAPO (initial only) & 3 & 46/63 & 0.67 & 1.89 & 3.0\% \\
        Adaptive + DAPO & 3 & \textbf{63/63} & \textbf{0.92} & \textbf{2.41} & 26.8\% \\
        \bottomrule
    \end{tabular*}

    \medskip
    \textbf{(c) Scale generalization: usable continuations beyond the training scales.}\par
    Despite zero Goal@3, Usable@3 remains substantial; H-best/H-end report
    heuristic improvement along prefixes/at endpoints over all problems.\par\smallskip
    \begin{tabular*}{\textwidth}{@{\extracolsep{\fill}}lrrrrrrrr@{}}
        \toprule
        Scale & Problems & Goal@3 $\uparrow$ & Usable@3 $\uparrow$
              & $L_{\mathrm{eff}}$ $\uparrow$ & H-best $\uparrow$ & H-end $\uparrow$
              & TO $\downarrow$ & Loop $\downarrow$ \\
        \midrule
        45 & 40 & 0.0 & 67.5 & 16.15 & 92.5 & 72.5 & 0.0 & 0.8 \\
        50 & 40 & 0.0 & 60.0 & 15.38 & 85.0 & 52.5 & 0.0 & 0.8 \\
        \bottomrule
    \end{tabular*}
    \par\smallskip
    \begin{tabular*}{\textwidth}{@{\extracolsep{\fill}}lrrrr@{}}
        \toprule
        & \multicolumn{2}{c}{Count Downward (baseline)}
        & \multicolumn{2}{c}{TRACS--Lazy} \\
        \cmidrule(lr){2-3}\cmidrule(lr){4-5}
        Scale & Solved/total $\uparrow$ & $Q$ $\uparrow$
              & Solved/total $\uparrow$ & $Q$ $\uparrow$ \\
        \midrule
        45 & 8/20 & 0.33 & \textbf{20/20} & \textbf{1.00} \\
        50 & 9/20 & 0.42 & \textbf{19/20} & \textbf{0.95} \\
        \bottomrule
    \end{tabular*}
\end{table}

\paragraph{Results.}
\textbf{Proposer training.} Continued DAPO training from SFT-1100steps
strengthens goal attainment while usability remains high and effective length
grows only modestly (Table~\ref{tab:ablations}(a)), consistent with more
goal-directed proposals. Legacy GRPO underperforms SFT-1100steps, showing that
policy optimization alone does not guarantee improvement. Its larger usability loss on hard problems
motivates learning signals that remain informative when complete solutions
are scarce.

\textbf{Search performance.}
With either SFT-1100steps or DAPO, TRACS achieves full coverage, substantially
improves $Q$, and reduces matched-quality expansions relative to Count Downward
(Table~\ref{tab:ablations}(b)). In paired seed-101 runs, DAPO additionally yields
higher plan quality averaged over paired expansion intervals
(Appendix~\ref{app:checkpoint-anytime}). Together with its stronger offline goal
attainment, this provides evidence of incremental gains from continued proposer
training. Window-random intervention already benefits
search; adaptive triggering improves further with the same sample count and
comparable request counts. Under adaptive triggering, three samples outperform
one but require more generations.

Under the same per-phase sampling cap, querying only the initial state yields
substantially smaller search gains than querying during search with TRACS.
One possible explanation is that repeated sampling from the initial state can
produce diverse candidate paths, but the resulting guidance remains tied to
the initial state regardless of how far search has progressed or where it
stalls. TRACS queries states that search has already reached, so the LLM can
propose continuations for the residual problem at the point where guidance is
needed.

The partial-only control retains most of the coverage gain over Count Downward
and still reduces matched-quality expansions after goal-reaching responses
are removed. These results show that partial responses alone improve solver
performance, particularly coverage, and that including goal-reaching responses
further improves plan quality.

\textbf{Scale generalization.} Complete-plan generation deteriorates at larger
scales, while the proposer retains the ability to generate usable prefixes
(Table~\ref{tab:ablations}(c)). In full search, TRACS--Lazy continues to
substantially improve coverage and $Q$ over Count Downward. Together, these
results indicate that TRACS can improve solver performance on difficult
problems beyond the proposer's training scales, providing evidence of
within-domain scale generalization.

\paragraph{Cross-domain transfer.}
In a separate experiment, we apply the Depots-trained DAPO proposer directly
to \textsc{ZenoTravel-Num} at scales 30 and 40, using target-domain prompts
without further training. The transfer run uses seed 101 and is paired with
archived Count Downward runs on the same problems. We use the same metrics as before to evaluate the effectiveness. The running configuration is consistent with the main experiment.

\begin{table}[!htb]
    \caption{\textbf{Independent Depots-to-ZenoTravel transfer test.}}
    \label{tab:cross-domain-transfer}
    \centering
    \footnotesize
    \setlength{\tabcolsep}{3pt}
    \begin{tabular*}{\textwidth}{@{\extracolsep{\fill}}lrrrrr@{}}
        \toprule
        & \multicolumn{2}{c}{Count Downward}
        & \multicolumn{2}{c}{TRACS--Lazy (Depots DAPO)} & \\
        \cmidrule(lr){2-3}\cmidrule(lr){4-5}
        Scale & Solved/total & $Q$ & Solved/total & $Q$ & Exp. reduction \\
        \midrule
        30 & 37/45 & 1.00 & 37/45 & 1.00 & 0.0\% \\
        40 & 5/15 & 1.00 & 5/15 & 1.00 & 0.0\% \\
        \bottomrule
    \end{tabular*}
\end{table}

On the completed pairs, direct transfer yields no improvement in final plan
quality or matched-quality search effort (Table~\ref{tab:cross-domain-transfer}).
Thus, the observed within-domain scale generalization does not establish
cross-domain transfer: a domain-independent search integration mechanism does
not ensure effective guidance from a proposer trained in another domain.

\section{Conclusion}

We introduced TRACS, which uses sparse, asynchronous LLM proposals to guide
native search while preserving plan validity and the base planner's conditional
completeness. Training combines solver-verified suffix supervision with rewards
for goal achievement and usable partial continuations, with penalties for
state cycles.

Across both domains, TRACS--Lazy combines full coverage with the highest
aggregate quality scores under the reported resource configurations.
Eager effects are smaller and mixed. Matched-quality comparisons show fewer
native expansions on difficult lazy-search problems, and Depots reruns retain
gains in coverage and $Q$. SFT improves continuation usability, while DAPO
strengthens offline goal attainment.
Adaptive multi-sample triggering improves search performance, and usable
continuations persist beyond the training scales.

The current implementation trains a separate proposer for each domain, although
the integration mechanism is domain-independent. In the future, it would be interesting to investigate the integration of off-the-shelf action fragment mining approaches \cite{DBLP:journals/ai/ZhuoK17,DBLP:conf/aaai/ZhuoNK13} and gradient-based mixed planning techniques \cite{DBLP:journals/ai/JinZXWK22} into our planning framwork, and
cross-domain training to improve generalization of our planner.

\subsection*{AI use statement}

OpenAI Codex assisted with literature discovery, manuscript drafting and
revision, the presentation of formal arguments, experimental protocol
refinement, data analysis and interpretation, figure and table preparation,
and implementation of author-specified methodological ideas. Google Gemini
assisted with early engineering implementation.

For training-data construction, DeepSeek-V4-Pro generated reasoning traces
around solver-verified action sequences
(Section~\ref{sec:training-data}). Qwen3.5-9B was trained as the TRACS
proposer, while DeepSeek-V4.1-Flash, GLM-4.7, and Kimi K2.6 were evaluated as
direct planning baselines; their roles and experimental settings are described
in Section~\ref{sec:experimental-setup} and
Appendix~\ref{app:experimental-details}.

The authors reviewed AI-assisted text and analyses, checked figures and tables
against their underlying data, checked formal claims against the native search
semantics and stated assumptions, and decomposed AI-assisted code into modules
for module-level functional testing. Action sequences in generated training
examples were replay-validated by the symbolic solver before use. The authors
take full responsibility for the final content of this work, including all
text, claims, code, figures, tables, and data artifacts produced with
generative-AI assistance.

\subsection*{Reproducibility statement}

Section~\ref{sec:method} specifies the TRACS components and completeness
assumptions. Appendices~\ref{app:runtime-algorithm} and~\ref{app:prompt-example}
provide the runtime algorithm and prompt format. Section~\ref{sec:training-data}
and Appendix~\ref{app:proposer-training} document data construction, training,
and rewards. Appendix~\ref{app:runtime-configuration} collects planner,
hardware, and inference settings. Appendix~\ref{app:evaluation-protocols}
defines the evaluation cutoffs, quality score, reference pools, paired comparisons,
and bootstrap procedures; Appendix~\ref{app:ablation-protocols} specifies the
ablation evaluations. Appendices~\ref{app:search-diagnostics},
\ref{app:repeatability}, and~\ref{app:checkpoint-anytime} report solution-quality
and intervention diagnostics, seeded reruns, and the paired checkpoint
comparison, respectively.

\bibliography{tracs_iclr2027}
\bibliographystyle{iclr2027_conference}

\clearpage
\appendix
\raggedbottom

\section{Runtime Algorithm and Asynchronous Control}
\label{app:runtime-algorithm}

Algorithm~\ref{alg:tracs-runtime} specifies control flow within one native
search phase, with a budget of $B$ state-level requests. The defaults are
$K=3$ generations per request and a shared allowance of $H=100$ integrated
transitions. Each request record $r$ stores the query state $s_q(r)$, a unique
run--phase identifier, and a remaining allowance $\mathrm{rem}_r$, initialized
to $H$.

\begin{algorithm}[H]
\caption{TRACS within one native search phase.}
\label{alg:tracs-runtime}
\small
\begin{algorithmic}[1]
\Require Problem $\mathcal{P}$; native phase $\mathcal{A}$; bounds $B,H$; samples $K$
\State Initialize $\mathcal{A}$ on $\mathcal{P}$ with its native search settings
\State Initialize monitor $M$, pending requests $P$, and adapter queue $Q$
\State $e\gets$ current run--phase identifier; $n\gets0$; $b\gets0$
\State Attach $M$ to native heuristic-evaluation and frontier-update events
\While{no native stopping limit has been reached}
    \ForAll{$(r,y)\in\Call{PollReady}{P}$} \Comment{samples from ready requests; no wait}
        \If{$r.\mathrm{phase}\neq e$ or $\mathrm{rem}_r=0$}
            \State \textbf{continue}
        \EndIf
        \State $\pi\gets\Call{ValidPrefix}{s_q(r),y}$ \Comment{validate from the recorded state}
        \State $m\gets\Call{AdmitBounded}{\mathcal{A},Q,\pi,\mathrm{rem}_r}$
        \State $\mathrm{rem}_r\gets\mathrm{rem}_r-m$ \Comment{shared by all $K$ generations}
    \EndFor
    \State $(w,o)\gets\Call{SelectNativeOrGuided}{\mathcal{A},Q}$
    \If{$w=\bot$} \Comment{both native Open and $Q$ are exhausted}
        \If{$P=\emptyset$}
            \State \textbf{break}
        \EndIf
        \State $\Call{WaitForReplyOrLimit}{P}$; \textbf{continue}
    \EndIf
    \State $x\gets\Call{NativeMaterializeAndEvaluate}{w}$
    \If{$x$ is rejected by native duplicate, bound, or dead-end checks}
        \State \textbf{continue}
    \EndIf
    \If{$x\models G$}
        \State \Return $\Call{NativeReconstructPlan}{x}$
    \EndIf
    \State $D\gets\Call{NativeExpand}{x}$ \Comment{close $x$; use native successor rules}
    \If{$\Call{DetectorEligible}{o}$} \Comment{exclude LLM-origin rollout steps}
        \State $n\gets n+1$; $\Call{ObserveExpansion}{M,x,D,n}$
        \State $\Call{UpdatePlateauWindowsIfDue}{M,n}$
        \State $q\gets\Call{SelectQuery}{M,x,n}$ \Comment{plateau $>$ global $>$ branch}
        \If{$q\neq\bot$, $b<B$, and $\Call{RequestPermitted}{M,P,q,n}$}
            \State Create record $r$ with $r.\mathrm{phase}=e$, $s_q(r)=q$, $\mathrm{rem}_r=H$
            \State $p_q\gets\Call{ResidualPrompt}{\mathcal{P},q}$
            \State $\Call{LaunchAsync}{P,r,p_q,K}$ \Comment{same prompt, independent samples}
            \State $b\gets b+1$; mark $q$ requested and start the shared cooldown
        \EndIf
    \EndIf
\EndWhile
\State \Return the native phase outcome at exhaustion or its stopping limit
\end{algorithmic}
\end{algorithm}

\subsection{Algorithm Conventions and Trigger Bookkeeping}
\label{app:trigger-bookkeeping}

\mbox{\textsc{NativeMaterializeAndEvaluate}} uses an already evaluated state in
eager search and materializes a selected edge in lazy search.
\mbox{\textsc{SelectNativeOrGuided}} uses ordinary Open ordering in eager search
($Q$ is empty), and gives the finite queue $Q$ priority in lazy search.
The origin tag $o$ distinguishes ordinary search from LLM-origin rollout steps;
$n$ counts ordinary base-search expansions, and $b$ counts issued requests.

The detectors update their statistics using information from state insertions,
expansions, and heuristic evaluations during native search. The monitor receives
heuristic evaluations from both ordinary search and LLM-guided steps, while only
ordinary expansions advance $n$. Eager plateau counters occupy a fixed-capacity
table indexed by rounded $h$ and are updated on state insertion and expansion;
lazy plateau counters update only on ordinary expansions. Plateau conditions are
checked at the end of each counting window.

\mbox{\textsc{SelectQuery}} applies the trigger criteria and priority order in
Section~\ref{sec:triggering}; \mbox{\textsc{RequestPermitted}} checks cooldown,
query-state deduplication, and the pending-request cap.
Appendix~\ref{app:intervention-settings} gives the window sizes, check intervals,
bucket-selection settings, and reset rules.

\subsection{Asynchronous Multi-Sample Requests}
\label{app:async-requests}

\mbox{\textsc{LaunchAsync}} serializes the query state once for the $K$
generations. They return as one batch after all attempts finish, fail, or time
out. At the start of each search iteration, the planner checks whether any
LLM responses have arrived. It validates each returned action sequence from its
original query state. If no responses are available, native search proceeds
without waiting. Responses whose run--phase identifier no longer matches the
current phase are discarded.

If both native Open and the adapter queue are empty but requests remain pending,
the phase waits for a reply or a stopping limit; exhaustion is declared only
when no pending requests remain. Returned plans and subsequent phases follow
the outer anytime schedule in Appendix~\ref{app:paired-run-configuration}.

Beyond the action-validity checks in Section~\ref{sec:proposal-validation},
\mbox{\textsc{ValidPrefix}} stops before the first canonical state revisit
within a candidate. Appendix~\ref{app:state-identity} defines this state identity.
A state previously seen elsewhere in native search does not by itself terminate
replay; native duplicate handling determines its admission. Any nonempty retained
prefix may be offered to the adapter, with no additional length threshold.
Empty responses, transport failures, and candidates with no valid first action
produce no prefix for integration.

\mbox{\textsc{AdmitBounded}} returns the number of transitions charged to the
request, $0\leq m\leq\mathrm{rem}_r$, and the algorithm subtracts $m$ from the
shared allowance. Eager integration charges admitted transitions; lazy integration
reserves allowance when transitions are scheduled in $Q$, so queued work already
counts toward the request's limit. The allowance is not reset between samples.

\begingroup
\raggedbottom
\setlength{\parskip}{4pt}
\setlength{\topsep}{3pt}
\setlength{\partopsep}{0pt}
\section{Prompt and Training-Example Format}
\label{app:prompt-example}

The following \textsc{Depots-Num} training example includes the full domain
documentation, residual problem, reasoning trace, and solver-verified action
sequence. Training and runtime prompts use this input format; the response
delimits its reasoning with \texttt{<think>} and \texttt{</think>}.

\subsection{Domain Documentation}

The domain description first defines the object types and state-query API.
Crates are both movable cargo and surfaces on which other crates can be placed.

\Needspace{5\baselineskip}
\begingroup
\small
\textbf{Entity hierarchy.}\par\nopagebreak[4]
\begin{verbatim}
Place
  Depot, Distributor
Locatable
  Truck, Hoist
  Surface
    Pallet, Crate
\end{verbatim}
\par\endgroup

\Needspace{5\baselineskip}
\begingroup
\small
\textbf{Boolean state queries.}\par\nopagebreak[4]
\begin{verbatim}
is_at(obj: Locatable, p: Place)  # object location
is_on(c: Crate, s: Surface)     # crate on a surface
is_in(c: Crate, t: Truck)       # crate inside a truck
is_clear(s: Surface)           # no crate on the surface
is_available(h: Hoist)         # hoist is free
is_lifting(h: Hoist, c: Crate)  # hoist holds the crate
\end{verbatim}
\Needspace{5\baselineskip}
\textbf{Numeric state queries (float).}\par\nopagebreak[4]
\begin{verbatim}
get_weight(c: Crate)           # crate weight
get_current_load(t: Truck)     # total truck load
get_load_limit(t: Truck)       # truck capacity
get_fuel_cost()                # accumulated fuel consumption
\end{verbatim}
\par\endgroup

The five action definitions below preserve the logical and numeric rules in
the domain file. \texttt{Pre} lists required predicates; \texttt{Add} and
\texttt{Del} list predicates made true and false. Numeric guards and updates
are written explicitly. Unmentioned state components remain unchanged.

\noindent\begin{minipage}{\linewidth}
\small
\textbf{Drive: move a truck and its cargo between places.}
\begin{verbatim}
action_Drive(x: Truck, y: Place, z: Place)
Pre:     is_at(x, y)
Add:     is_at(x, z)
Del:     is_at(x, y)
Numeric: get_fuel_cost() += 10
\end{verbatim}
\end{minipage}\par

\noindent\begin{minipage}{\linewidth}
\small
\textbf{Lift: pick up a clear crate from a surface.}
\begin{verbatim}
action_Lift(x: Hoist, y: Crate, z: Surface, p: Place)
Pre:     is_at(x, p), is_at(y, p), is_available(x),
         is_on(y, z), is_clear(y)
Add:     is_lifting(x, y), is_clear(z)
Del:     is_available(x), is_on(y, z), is_at(y, p), is_clear(y)
Numeric: get_fuel_cost() += 1
\end{verbatim}
\end{minipage}\par

\noindent\begin{minipage}{\linewidth}
\small
\textbf{Drop: place a held crate on a clear surface.}
\begin{verbatim}
action_Drop(x: Hoist, y: Crate, z: Surface, p: Place)
Pre:     is_at(x, p), is_at(z, p), is_lifting(x, y), is_clear(z)
Add:     is_available(x), is_on(y, z), is_at(y, p), is_clear(y)
Del:     is_lifting(x, y), is_clear(z)
\end{verbatim}
\end{minipage}\par

\noindent\begin{minipage}{\linewidth}
\small
\textbf{Load: put a held crate into a truck with sufficient capacity.}
\begin{verbatim}
action_Load(x: Hoist, y: Crate, z: Truck, p: Place)
Pre:     is_at(x, p), is_at(z, p), is_lifting(x, y)
Guard:   get_current_load(z) + get_weight(y) <= get_load_limit(z)
Add:     is_available(x), is_in(y, z)
Del:     is_lifting(x, y)
Numeric: get_current_load(z) += get_weight(y)
\end{verbatim}
\end{minipage}\par

\noindent\begin{minipage}{\linewidth}
\small
\textbf{Unload: take a crate from a truck using a free hoist.}
\begin{verbatim}
action_Unload(x: Hoist, y: Crate, z: Truck, p: Place)
Pre:     is_at(x, p), is_at(z, p), is_available(x), is_in(y, z)
Add:     is_lifting(x, y)
Del:     is_available(x), is_in(y, z)
Numeric: get_current_load(z) -= get_weight(y)
\end{verbatim}
\end{minipage}\par

\Needspace{7\baselineskip}
\subsection{Serialized Residual Problem}

The problem file gives the following objects, numerical values, true logical
predicates, and seven goals. No objects or goals are omitted. The supplied
state already has crates in a truck and a hoist holding a crate, illustrating
why the proposer must reason from the current residual state.

\Needspace{5\baselineskip}
\begingroup
\small
\textbf{Objects and current numerical state.}\par\nopagebreak[4]
\begin{verbatim}
Crates: crate0, crate1, crate2, crate3, crate4, crate5, crate6, crate7
Depots: depot0
Distributors: distributor0, distributor1
Hoists: hoist0, hoist1, hoist2
Pallets: pallet0, pallet1, pallet2, pallet3, pallet4
Trucks: truck0

get_current_load(truck0) = 533
get_fuel_cost() = 38
get_load_limit(truck0) = 643
get_weight(crate0) = 69
get_weight(crate1) = 61
get_weight(crate2) = 80
get_weight(crate3) = 39
get_weight(crate4) = 117
get_weight(crate5) = 80
get_weight(crate6) = 157
get_weight(crate7) = 129
\end{verbatim}
\par\endgroup

\noindent\begin{minipage}{\linewidth}
\small
\textbf{Current logical state.}\par\nopagebreak[4]
\begin{verbatim}
is_at(crate2, distributor0)
is_at(crate3, depot0)
is_at(hoist0, depot0)
is_at(hoist1, distributor1)
is_at(hoist2, distributor0)
is_at(pallet0, depot0)
is_at(pallet1, distributor1)
is_at(pallet2, depot0)
is_at(pallet3, depot0)
is_at(pallet4, distributor0)
is_at(truck0, depot0)
is_available(hoist0)
is_available(hoist1)
is_clear(crate2)
is_clear(crate3)
is_clear(pallet0)
is_clear(pallet1)
is_clear(pallet3)
is_in(crate0, truck0)
is_in(crate1, truck0)
is_in(crate4, truck0)
is_in(crate6, truck0)
is_in(crate7, truck0)
is_lifting(hoist2, crate5)
is_on(crate2, pallet4)
is_on(crate3, pallet2)
\end{verbatim}
\end{minipage}\par

\Needspace{5\baselineskip}
\begingroup
\small
\textbf{Goals.}\par\nopagebreak[4]
\begin{verbatim}
is_on(crate2, pallet0)
is_on(crate5, crate2)
is_on(crate0, pallet1)
is_on(crate3, pallet2)
is_on(crate4, crate3)
is_on(crate6, crate4)
is_on(crate7, pallet4)
\end{verbatim}
\par\endgroup

\Needspace{7\baselineskip}
\subsection{Reasoning Trace and Action Sequence}

The response combines a reasoning trace with a Python code block of grounded
action calls. The trace below explains the accompanying sequence,
including the capacity calculation, preservation of an existing goal, and
ordering of actions at different locations.

\Needspace{6\baselineskip}
\begingroup
\small
\noindent\textbf{Reasoning trace.}\par\nopagebreak[4]
\noindent\texttt{<think>}\par\nopagebreak[4]

\noindent\textbf{1. Identify current progress and the remaining goals.}
This is not an untouched logistics problem. \texttt{truck0} already contains
five crates with a total load of 533, and \texttt{hoist2} is holding
\texttt{crate5} at \texttt{distributor0}. First compare the current state
against every goal to avoid repeating work that is already complete.
\begin{enumerate}
\setlength{\itemsep}{0pt}
\setlength{\parsep}{0pt}
\setlength{\topsep}{2pt}
\item \texttt{is\_on(crate2, pallet0)} is not satisfied: \texttt{crate2}
      is still on \texttt{pallet4} at \texttt{distributor0}.
\item \texttt{is\_on(crate5, crate2)} is not satisfied: \texttt{hoist2}
      is holding \texttt{crate5} at \texttt{distributor0}.
\item \texttt{is\_on(crate0, pallet1)} is not satisfied: \texttt{crate0}
      is inside \texttt{truck0}.
\item \texttt{is\_on(crate3, pallet2)} is already satisfied, and
      \texttt{crate3} is clear.
\item \texttt{is\_on(crate4, crate3)} is not satisfied: \texttt{crate4}
      is inside \texttt{truck0}.
\item \texttt{is\_on(crate6, crate4)} is not satisfied: \texttt{crate6}
      is inside \texttt{truck0}.
\item \texttt{is\_on(crate7, pallet4)} is not satisfied: \texttt{crate7}
      is inside \texttt{truck0}, and \texttt{crate2} still occupies
      \texttt{pallet4}.
\end{enumerate}
Only one goal is currently satisfied. Preserve \texttt{crate3} on
\texttt{pallet2} and extend that stack to
\texttt{pallet2 <- crate3 <- crate4 <- crate6}. The other required structures
are \texttt{pallet0 <- crate2 <- crate5} at \texttt{depot0},
\texttt{pallet4 <- crate7} at \texttt{distributor0}, and
\texttt{pallet1 <- crate0} at \texttt{distributor1}.

\noindent\textbf{2. Analyze locations and transport directions.}
The goals involve three places. \texttt{crate2} and \texttt{crate5} are at
\texttt{distributor0} and must reach \texttt{depot0}. \texttt{crate4} and
\texttt{crate6} are already in the truck, which starts at \texttt{depot0};
they can be unloaded and stacked after its return. \texttt{crate7} must be
left on \texttt{pallet4} at \texttt{distributor0}, while \texttt{crate0}
can remain in the truck until the final delivery to \texttt{distributor1}.

A suitable route is
\texttt{depot0 -> distributor0 -> depot0 -> distributor1}. At
\texttt{distributor0}, exchange cargo by unloading \texttt{crate7} and
collecting \texttt{crate2} and \texttt{crate5}. After returning to
\texttt{depot0}, complete the two local stacks, then deliver \texttt{crate0}
to \texttt{distributor1}.

\noindent\textbf{3. Resolve the capacity constraint before departure.}
The truck's load is 533 and its capacity is 643, leaving only 110. Both
\texttt{crate5} and \texttt{crate2} weigh 80, so loading both without
first unloading cargo would give $533+80+80=693$, exceeding the limit.

\texttt{crate1} weighs 61 and belongs to no goal structure. Unload it at
\texttt{depot0} with the available \texttt{hoist0}, reducing the load to
$533-61=472$. The hoist can keep holding \texttt{crate1} while the truck
travels to \texttt{distributor0}. After the truck returns, place
\texttt{crate1} on the currently clear \texttt{pallet3} to free the hoist.

\noindent\textbf{4. Exchange cargo at distributor0.}
On arrival, \texttt{hoist2} is holding \texttt{crate5}. Load that crate
first: the truck's load rises from 472 to 552, still within capacity, and
the hoist becomes available.

\texttt{pallet4}, the destination for \texttt{crate7}, is occupied by
\texttt{crate2}. Lift \texttt{crate2} from \texttt{pallet4}, making the
pallet clear, and load the crate. The new load is $552+80=632\leq643$:
only 11 units of capacity remain, but the limit is respected.

Unload \texttt{crate7} with the now-available hoist, reducing the load to
$632-129=503$. Once the hoist holds \texttt{crate7}, placing it no longer
requires the truck to be present. The truck can return to \texttt{depot0}
with \texttt{crate2}, \texttt{crate5}, and the remaining cargo;
\texttt{hoist2} can subsequently place \texttt{crate7} on the cleared
\texttt{pallet4} to complete the local goal.

\noindent\textbf{5. Preserve the existing goal and build both depot0 stacks.}
After the truck returns, \texttt{hoist0} is still holding \texttt{crate1}.
Place it on the clear \texttt{pallet3}, freeing the hoist without affecting
any goal.

Build the stack above \texttt{crate3}. Its goal relation with
\texttt{pallet2} already holds, so leave \texttt{crate3} in place. Because
it is clear, unload \texttt{crate4} and place it directly on
\texttt{crate3}. The newly placed \texttt{crate4} is clear; unload
\texttt{crate6} and place it on \texttt{crate4}. This preserves the
initially satisfied goal while completing the taller stack.

For the other stack, unload \texttt{crate2} and place it on the clear
\texttt{pallet0}. Then unload \texttt{crate5} and place it on
\texttt{crate2}, which is now a clear supporting surface.

After these unloads, only \texttt{crate0}, weighing 69, remains in the
truck. It can now travel to \texttt{distributor1}. Once \texttt{hoist0}
has unloaded \texttt{crate5}, the truck's departure and the hoist's final
placement are independent: the truck can move first, and the hoist can
finish placing \texttt{crate5} at \texttt{depot0}.

\noindent\textbf{6. Complete the final goal at distributor1.}
\texttt{hoist1} has been available since the initial state, and
\texttt{pallet1} remains clear. When the truck arrives, unload
\texttt{crate0} with \texttt{hoist1} and place it on \texttt{pallet1}.

Check the final state: \texttt{crate3} remains on \texttt{pallet2}, with
\texttt{crate4} and \texttt{crate6} stacked above it; \texttt{crate2}
and \texttt{crate5} form the stack on \texttt{pallet0}; \texttt{crate7}
is on \texttt{pallet4}; and \texttt{crate0} is on \texttt{pallet1}.
All seven goals hold.

Three Drive actions increase fuel consumption from 38 to 68. Lifting
\texttt{crate2} from \texttt{pallet4} adds one more unit, giving a final
value of 69. The maximum load during the loading stages is 632, below the
capacity of 643.\par\nopagebreak[4]
\noindent\texttt{</think>}
\par\endgroup

\noindent\begin{minipage}{\linewidth}
\small
\textbf{Original action sequence.}\par\nopagebreak[4]
\begin{verbatim}
```python
action_Unload(hoist0, crate1, truck0, depot0)
action_Drive(truck0, depot0, distributor0)
action_Load(hoist2, crate5, truck0, distributor0)
action_Lift(hoist2, crate2, pallet4, distributor0)
action_Load(hoist2, crate2, truck0, distributor0)
action_Unload(hoist2, crate7, truck0, distributor0)
action_Drive(truck0, distributor0, depot0)
action_Drop(hoist0, crate1, pallet3, depot0)
action_Drop(hoist2, crate7, pallet4, distributor0)
action_Unload(hoist0, crate4, truck0, depot0)
action_Drop(hoist0, crate4, crate3, depot0)
action_Unload(hoist0, crate6, truck0, depot0)
action_Drop(hoist0, crate6, crate4, depot0)
action_Unload(hoist0, crate2, truck0, depot0)
action_Drop(hoist0, crate2, pallet0, depot0)
action_Unload(hoist0, crate5, truck0, depot0)
action_Drive(truck0, depot0, distributor1)
action_Drop(hoist0, crate5, crate2, depot0)
action_Unload(hoist1, crate0, truck0, distributor1)
action_Drop(hoist1, crate0, pallet1, distributor1)
```
\end{verbatim}
\end{minipage}\par

Replaying this 20-action sequence satisfies all seven goals, with final
truck load zero, peak load 632, and accumulated fuel cost 69. Runtime
validation uses the action block, following Appendix~\ref{app:async-requests};
the reasoning text does not establish validity.

\endgroup
\section{Experimental Configuration and Supplementary Results}
\label{app:experimental-details}

\subsection{Training and Reward Details}
\label{app:proposer-training}

\subsubsection{Data and Optimization}

For the residual-task construction in Section~\ref{sec:training-data}, we set
$p=3$. For a solution of length $n$, consecutive cuts and trajectory boundaries
are separated by at least $\max(10,\lceil0.15n\rceil)$ actions when the length
permits. Shorter solutions receive one interior cut when available.

Both training stages update all Qwen3.5-9B parameters with the settings in
Table~\ref{tab:training-hyperparameters}. DAPO's dynamic resampling is capped at
ten generation batches.

\begin{table}[H]
    \caption{Proposer-training hyperparameters. Batch denotes prompts per
    optimizer update.}
    \label{tab:training-hyperparameters}
    \centering
    \small
    \setlength{\tabcolsep}{5pt}
    \begin{tabular}{@{}p{0.28\textwidth}p{0.22\textwidth}p{0.36\textwidth}@{}}
        \toprule
        Setting & SFT & DAPO \\
        \midrule
        Training epochs & 3 & 1 \\
        Learning rate & $2\times10^{-6}$ & $1\times10^{-6}$ \\
        Batch / rollouts per prompt & 16 / -- & 8 / 8 \\
        Maximum lengths & 16,384 total & 16,384 prompt $+$ 16,384 response \\
        Sampling $(T,p)$ & -- & $(1.0,1.0)$ \\
        PPO epochs & -- & 1 \\
        \raggedright Policy-ratio clip widths $(\ell,u)$ & -- & $(0.20,0.28)$ \\
        Dual-clipping constant $c$ & -- & 10 \\
        KL penalty coefficient & -- & 0 \\
        \bottomrule
    \end{tabular}
\end{table}

The policy-ratio clipping interval is $[1-\ell,1+u]$; $c$ is the
dual-clipping constant.

For SFT, we set $\lambda=2$ in Equation~\ref{eq:sft-loss}. Critical token
positions are identified by overlap with numerical object identifiers or
arguments in the action block. The aligned weight vectors are computed offline
and loaded directly during training.

\subsubsection{State Identity and Effective Length}
\label{app:state-identity}
A canonical state ID is the identifier assigned by the native state registry
within one preprocessed task. Equality is determined by the packed propositional
values and retained regular numeric fluents. Static constants are shared across
states, and derived numeric expressions are recomputed. Variables used only
for objective accumulation are stored separately from the identity key, together
with the planner's path-cost bookkeeping. IDs are compared only within the same
task and registry.

In our tasks, native preprocessing classifies \texttt{fuel\_cost} in
\textsc{Depots-Num} and \texttt{total-fuel-used} in \textsc{ZenoTravel-Num} as
such objective-only variables. Their accumulated values do not affect action
applicability, feasibility-relevant effects, or goal satisfaction. They therefore
remain available for cost evaluation without distinguishing otherwise identical
search states. Dynamic quantities that constrain future actions, including
\texttt{current\_load}, remaining \texttt{fuel}, and \texttt{onboard}, remain in
the state representation when relevant to the compiled task. TRACS reuses this
native distinction; a variable that affects feasibility cannot be omitted merely
because it also appears in the objective. Thus a state-ID revisit denotes a
return to the same native search state, potentially with a different accumulated
cost. With nonnegative additive costs, such revisits indicate redundancy in the
action sequence and may reflect inefficient back-and-forth exploration or
attempts to inflate rewards through repeated actions.

\paragraph{Effective length and repeated actions.}
For the executable actions $(a_1,\ldots,a_L)$ and replayed states
$(s_0,\ldots,s_L)$, a repeated canonical state ID at positions $i<j$
identifies a cycle covering action positions $i+1,\ldots,j$. Let
$\mathcal{A}_{\mathrm{loop}}$ be the union of all such positions. Let
$\mathcal{A}_{\mathrm{rep}}$ contain every action position whose grounded
call, including its arguments, has appeared earlier in the sequence. These
later occurrences are excluded even without a state revisit. Training and
offline evaluation both use
\begin{equation}
L_{\mathrm{eff}}=L-\left|\mathcal{A}_{\mathrm{loop}}\cup
\mathcal{A}_{\mathrm{rep}}\right|.
\label{eq:effective-length}
\end{equation}
The union ensures that each position is subtracted only once. During training
and offline evaluation, replay continues after state revisits, so subsequent
executable actions can still contribute to $L_{\mathrm{eff}}$.

State cycles can contain distinct grounded calls, while a repeated call can be
necessary in a different state without forming a cycle. Excluding repeated
calls is a conservative progress proxy: we assume necessary exact repetitions
are relatively infrequent and accept some under-crediting to prevent repeated
calls from inflating length rewards. This discount neither invalidates an
applicable action nor prohibits its use by native search. Only state-cycle
positions incur $P_{\mathrm{loop}}$; repeated calls alone do not.

\subsubsection{Reward Constants}
For Equations~\ref{eq:solver-grounded-reward} and~\ref{eq:reward-components}, we use
$L_{\min}=15$, $L_{\mathrm{cap}}=40$, $w_{\mathrm{len}}=4$,
$w_{\mathrm{best}}=2$, $w_{\mathrm{final}}=1$, $\epsilon_h=1$,
$r_{\mathrm{floor}}=-4$, and $r_{\mathrm{fail}}=-5$. The remaining terms are
\begin{equation}
\begin{aligned}
R_{\mathrm{goal}}(C)&=10+\min\!\left(2,\frac{20}{\max(C,1)}\right),\\
P_{\mathrm{loop}}&=\mathbb{I}[|\mathcal{A}_{\mathrm{loop}}|>0]
 +0.25|\mathcal{A}_{\mathrm{loop}}|,\\
P_{\mathrm{invalid}}&=0.5\,\mathbb{I}[\text{invalid termination}].
\end{aligned}
\label{eq:reward-constants}
\end{equation}
Non-goal responses meeting $L_{\min}$ score in $[-4,7]$, above
$r_{\mathrm{fail}}=-5$ and below the goal reward in $(10,12]$.

All heuristic values used by the DAPO reward are computed with NLM-CutPlan's
numeric LM-cut heuristic.

\subsubsection{Legacy GRPO Control}
\label{app:legacy-grpo}

The Legacy GRPO checkpoint in Table~\ref{tab:ablations} comes from an earlier
recipe that already rewarded executable progress, but treated complete-plan
generation as the training objective. For a generated trajectory $\pi$ ending
in state $s_n$, its per-trajectory reward was
\begin{equation}
R_{\mathrm{old}}(\pi)
=R_{\mathrm{goal}}^{\mathrm{old}}
 +R_{\mathrm{step}}^{\mathrm{old}}
 -P_{\mathrm{error}}^{\mathrm{old}}
 +R_{\mathrm{eff}}^{\mathrm{old}},
\label{eq:legacy-grpo-reward}
\end{equation}
where $R_{\mathrm{goal}}^{\mathrm{old}}$ gives a dominant reward when
$s_n\models G$ and penalizes a valid but incomplete plan. The dense term was
\begin{equation}
R_{\mathrm{step}}^{\mathrm{old}}
=\min\!\left(
R_{\mathrm{cap}},
\sum_{i=1}^{n}\beta\,
\mathbb{I}[a_i\text{ is applicable}]\,\Omega(a_i)
\right),
\label{eq:legacy-grpo-step}
\end{equation}
with $\Omega(a_i)=\mathbb{I}[a_i\notin\{a_1,\ldots,a_{i-1}\}]$. Thus the
control rewarded previously unseen grounded action calls when applicable,
up to a reward cap. The remaining terms penalized action failures and gave
successful plans an inverse-cost bonus proportional to $1/C(\pi)$.

\textbf{Example: legal actions that inflate reward.} In a non-goal
\textsc{Depots-Num} state, lift and replace each of three clear crates on its
original support using available hoists. All six grounded calls can be distinct
and executable, yet each pair restores the same canonical state while adding
cost. The legacy step term alone can credit all six; the current rule marks all six
positions as cyclic, yielding $L_{\mathrm{eff}}=0$ and $r_{\mathrm{fail}}$.
In a longer partial response that still meets $L_{\min}$, cyclic positions
also incur $P_{\mathrm{loop}}$.

\paragraph{Complete-solution group dropout.}
To keep optimization focused on complete solutions, the legacy recipe applied
group dropout after computing the trajectory-specific rewards. This was intended
to discourage convergence to executable but consistently incomplete outputs,
or ``graceful failures.'' For a group of $K_{\mathrm{train}}$ trajectories,
distinct from the runtime sampling count $K$, let
$g_i=\mathbb{I}[s_{L_i}^{(i)}\models G]$. If no response reached the goal,
the rule replaced every reward in the group by the minimum score
$r_{\mathrm{drop}}=-5$, regardless of partial progress. Consequently,
\begin{equation}
\bar R=r_{\mathrm{drop}},\qquad \sigma_R=0,\qquad
A_i=\frac{R_i-\bar R}{\sigma_R+\epsilon}=0\quad\forall i.
\label{eq:legacy-group-dropout}
\end{equation}
\paragraph{Current group criterion.}
We now train the model as a search proposer, for which both complete solutions
and usable partial continuations are useful outputs. A group receives the
uniform minimum score only when every response misses the goal and falls below
$L_{\min}$ effective actions. This follows directly from the failure
branch of Equation~\ref{eq:solver-grounded-reward}, without an additional
group-level override. A goal-reaching response receives $R_{\mathrm{goal}}(C)$
regardless of length. The two criteria can be written as
\begin{equation}
\begin{aligned}
u_i &= \mathbb{I}\!\left[g_i=1\ \lor\
L_{\mathrm{eff}}^{(i)}\geq L_{\min}\right],\\
D_{\mathrm{old}} &= \mathbb{I}\!\left[\sum_{i=1}^{K_{\mathrm{train}}}g_i=0\right],
\qquad
D_{\mathrm{cur}} = \mathbb{I}\!\left[\sum_{i=1}^{K_{\mathrm{train}}}u_i=0\right].
\end{aligned}
\label{eq:group-dropout-events}
\end{equation}
For the same sampled group, $g_i\leq u_i$ implies
$D_{\mathrm{cur}}\leq D_{\mathrm{old}}$. In particular, a group with no complete
solution but at least one sufficiently long effective prefix is no longer
forced to a uniform failure score.

\textbf{Example: different progress, identical rewards.} Four unsuccessful
responses with effective lengths 0, 0, 20, and 30 all receive $-5$ under the
legacy override, giving zero relative advantages. Under the current reward,
the last two meet $L_{\min}=15$ and score above failures; without penalties or
heuristic bonuses, their length rewards also distinguish them from each other.

Hard problems can therefore supply learning signals through differences in
usable progress before the model can reliably solve them. This can improve
sample efficiency and reduce training's bias toward easy, already-solvable
problems. Other zero-variance groups also remain possible,
including equal rewards among usable responses; DAPO's dynamic sampling filters
these groups. The Legacy GRPO control compares the combined reward and
optimization recipes, without isolating the optimizer change.

\subsection{Planner and Runtime Configuration}
\label{app:runtime-configuration}

\subsubsection{Native Planners and Deployment}
\label{app:paired-run-configuration}

Table~\ref{tab:backbone-configurations} specifies the anytime schedules used
by each backbone and its TRACS variant. Thread allocations are reported in
Table~\ref{tab:deployment-resources}; search time limits are given in
Section~\ref{sec:experimental-setup}.

\begin{table}[H]
    \caption{Native anytime configurations. The incumbent bound is passed from
    one phase to the next in both backbones.}
    \label{tab:backbone-configurations}
    \centering
    \small
    \setlength{\tabcolsep}{4pt}
    \begin{tabular}{@{}p{0.20\textwidth}p{0.34\textwidth}p{0.38\textwidth}@{}}
        \toprule
        Backbone & Heuristic & Search schedule \\
        \midrule
        \raggedright Eager:\newline\mbox{NLM-CutPlan} &
        \raggedright Numeric LM-cut with second-order simplification,
        10 bound iterations, and sub-unit ceilings &
        \raggedright Eager best-first search, tie-broken by
        $(h_{\mathrm{NLM}},h_{\mathrm{goal}})$; closed states are not reopened;
        the final phase is repeated \tabularnewline
        \addlinespace
        \raggedright Lazy:\newline\mbox{Count Downward} &
        \raggedright Interval-relaxed $h_{\mathrm{FF}}$ with unit-cost
        heuristic evaluation &
        \raggedright Lazy greedy search with unit and native costs, followed by
        lazy weighted A* with $w\in\{5,3,2,1\}$; preferred operators use
        $h_{\mathrm{FF}}$ \tabularnewline
        \bottomrule
    \end{tabular}
\end{table}

Table~\ref{tab:deployment-resources} lists the reported resource profiles.
Earlier Depots experiments used varying containers; exact CPU models and vCPU
quotas were not retained in their archived run metadata. The CPU entries thus
describe reported profiles, not verified allocations for every historical run.
Saved scheduling settings are detailed below, and
Appendix~\ref{app:search-throughput} examines actual search throughput.
API model inference is hosted by the providers.

\begin{table}[H]
    \caption{\textbf{Reported resource profiles.} CPU profiles are not uniform
    across all archived runs. vCPU counts describe host allocations;
    native search thread counts are per solver instance.
    Concurrent jobs share host resources. Host memory capacity was sufficient
    for the experiments.}
    \label{tab:deployment-resources}
    \centering
    \small
    \begin{tabular}{@{}p{0.30\textwidth}p{0.31\textwidth}p{0.33\textwidth}@{}}
        \toprule
        Resource & Native baselines & TRACS \\
        \midrule
        CPU model & Intel Xeon\newline Platinum 8352V & Intel Xeon\newline Platinum 8358 \\
        Reported CPU frequency & 2.10\,GHz & 2.60\,GHz \\
        Allocated vCPUs & 32 & 16 \\
        Native search threads & Eager: 18; lazy: 1 & Eager: 18; lazy: 1 \\
        GPU model / count & No GPU computation & $1\times$ A800 (80\,GB) \\
        GPU sharing across jobs & Not applicable & Shared inference service \\
        Inference concurrency limit & Not applicable & 100 sampled sequences \\
        \bottomrule
    \end{tabular}
\end{table}

The default scheduling caps are eight concurrent instances at scales 10--30
and two at scale 40. The archived Depots Count Downward baseline instead records
four concurrent instances at scales 10--30; its scale-40 concurrency was not
retained. Both eager deployments record
\texttt{OMP\_NUM\_THREADS=18}; container-visible CPU counts do not specify
the allocated vCPU quota.

Concurrent TRACS solvers submit requests as needed to a single shared vLLM
endpoint hosting the proposer under evaluation. The service is configured to
run at most 100 sampled sequences concurrently. Excess demand would be queued,
but no queueing due to this limit was observed during the experiments.
During solver runs, the GPU is dedicated to this inference service, with no
other GPU workloads. GPU utilization and GPU time were not separately measured.
No GPU out-of-memory errors were observed on the 80\,GB device.

\paragraph{Timing and resource scope.}
The wall-clock timer starts with native anytime search and spans all phases.
Translation and model/service startup are excluded; waiting, replay, and
reinsertion during search consume the same allowance. These timing rules apply
to all wall-clock cutoffs; Appendix~\ref{app:evaluation-protocols} explains the
two evaluation protocols and their interpretation.

\subsubsection{Intervention and Inference Settings}
\label{app:intervention-settings}

Table~\ref{tab:runtime-hyperparameters} lists the principal detector values at
scales 10 and 20. The eager scale-40 profile halves expansion-count intervals
and minimum-count thresholds. For lazy search, the plateau window stays fixed,
while stall, cooldown, and branch-check intervals are multiplied by 0.5 at
scale 30 and 0.25 at scale 40. Other criteria are unchanged.

\begin{table}[H]
    \caption{Principal trigger settings before scale-dependent adjustments. Expansion
    intervals exclude LLM-origin rollout steps; confirmation/reset values
    count windows, and ancestor depth counts parent links.}
    \label{tab:runtime-hyperparameters}
    \centering
    \small
    \setlength{\tabcolsep}{4pt}
    \begin{tabular}{@{}p{0.30\textwidth}p{0.28\textwidth}p{0.28\textwidth}@{}}
        \toprule
        Setting & Eager & Lazy \\
        \midrule
        \raggedright Plateau analysis/window & 65,536 & 65,536 \\
        \raggedright Confirmation windows & 3 & 2 \\
        \raggedright Reset windows & 4 & 2 \\
        \raggedright Plateau qualification &
        \raggedright 4,096 expanded;\newline 1,024 net growth;\newline ratio 1.05 &
        \raggedright 16,384 expanded;\newline share 0.25 \tabularnewline
        \raggedright Global-stall interval & 500,000 & 500,000 \\
        \raggedright Branch-check interval & 100,000 & 100,000 \\
        \raggedright Ancestor depth & 20 & 20 \\
        \raggedright Shared request gap & 100,000 & 500,000 \\
        \bottomrule
    \end{tabular}
\end{table}

Reset windows determine when a bucket's plateau episode ends. Eager search
resets the bucket's plateau history and activation state after four consecutive
nonqualifying windows, or when a nonqualifying bucket has received no newly
opened states for four consecutive windows. The latter case also clears the
per-bucket request cooldown; the former retains it. Lazy search deactivates an
active bucket after two consecutive nonqualifying windows and clears its
request eligibility and since-request expansion count. Both detectors require
fresh confirmation before reactivation.

Each native phase permits at most $B=10$ state-level requests, except that
TRACS--Lazy at scale 40 permits $B=15$. By default, each request produces three
independent samples with temperature
0.7, top-$p$ 0.9, and a 16,384-token response limit. At an eager plateau
opportunity, TRACS selects among at most three candidate buckets; the lazy detector selects the
busiest confirmed qualifying bucket.

\subsubsection{End-to-End API Baselines}
\label{app:api-baselines}

Kimi K2.6 uses
thinking mode, $(T,p)=(1.0,0.95)$, and a 32,768-token completion limit.
DeepSeek-V4.1-Flash uses its low-reasoning setting,
provider-default sampling, and a 32,768-token completion limit. GLM-4.7 uses
thinking mode, $(T,p)=(1.0,0.95)$, and the same 32,768-token limit.

Transport, rate-limit, and empty-response failures are rerun rather than
interpreted as planning failures. A generation timeout counts as a failed
attempt, as does a returned completion that is unparsable, inapplicable, or does
not reach the goal. Provider
usage schemas do not consistently separate hidden reasoning from answer tokens,
so the configured limits and provider-reported completion tokens are not treated
as a common measure of FLOPs. The raw usage and response artifacts are retained
for reproducibility.

\subsection{Evaluation Metrics and Statistical Protocols}
\label{app:evaluation-protocols}

\paragraph{Rationale for the evaluation protocols.}
We use two complementary evaluation cutoffs. Wall-clock cutoffs directly
measure the coverage and plan quality achieved within a given time allowance,
but controlled comparisons require comparable hardware and resource
allocations. Native baselines and TRACS use different CPU configurations,
and TRACS additionally uses GPU inference (Appendix~\ref{app:paired-run-configuration}).
The Depots throughput diagnostics in Appendix~\ref{app:search-throughput}
show that TRACS does not have higher aggregate native-search throughput,
although they do not isolate hardware effects.

Paired expansion cutoffs reduce dependence on execution speed by comparing
search progress over a common range of native expansions. Within this range,
we report coverage and the expansions required to reach matched plan quality.
These comparisons are restricted to the same backbone because eager and lazy
search perform different work per expansion. Expansion counts exclude
inference, replay, and reinsertion overhead; asynchronous response timing can
also affect the search trajectory. Thus, wall-clock results characterize
performance under the reported deployments, while paired expansion results
quantify changes in native search expansion requirements. Together, they
assess practical outcomes and search behavior without establishing
equal-compute efficiency or hardware-independent speedup.

\paragraph{Cutoff definitions and use.}
All solver runs are subject to the scale-specific wall-clock limit $T_i$ in
Section~\ref{sec:experimental-setup}. Wall-clock evaluation uses the best plan
available by $T_i$. A paired expansion cutoff $C_i$ is the smaller total
expansion count recorded by two runs of the same backbone. It is applied to
their logs after execution, rather than used as a separate stopping rule, and
keeps both observations within their recorded expansion ranges. The cutoff
is problem- and pair-specific, so it does not define a common expansion
budget across configurations. In particular, the same baseline can have
different coverage when paired with different TRACS runs.

The table below lists the metric columns from each results table in the main
text and appendices, grouped by the evaluation cutoff used to compute them.
Request, validation, and admission diagnostics are described separately in
Appendix~\ref{app:search-diagnostics}; API and offline proposer evaluations
retain their attempt budgets.
\begin{center}
\small
\setlength{\tabcolsep}{4pt}
\begin{tabular}{@{}p{0.18\textwidth}p{0.34\textwidth}p{0.42\textwidth}@{}}
    \toprule
    Results table & Wall-clock cutoff & Paired expansion cutoff \\
    \midrule
    Table~\ref{tab:main-results} (solvers) & $Q$; solved count & -- \\
    Table~\ref{tab:expansion-results} & -- & Matched-quality expansion reduction \\
    Table~\ref{tab:ablations}(b) & Coverage; $Q$ & Expansion reduction \\
    Table~\ref{tab:ablations}(c), full search & $Q$; solved count & -- \\
    Table~\ref{tab:search-diagnostics} & -- & Cost W/T/L \\
    Table~\ref{tab:lazy-repeatability} & $Q$ & Coverage; expansion reduction \\
    Table~\ref{tab:checkpoint-anytime} & -- & Anytime quality over the paired interval \\
    \bottomrule
\end{tabular}
\end{center}

\subsubsection{Terminal Quality and Coverage}
\label{app:terminal-quality}

\paragraph{Reference pool.}
Let $\mathcal{M}$ contain the four solver configurations in
Table~\ref{tab:main-results}: NLM-CutPlan, TRACS--Eager, Count Downward, and
TRACS--Lazy. Let $c_i^m(t)$ be the lowest native plan cost found by solver $m$
by time $t$, or $+\infty$ if it has found no valid plan. An incumbent from a
run that terminates normally before $T_i$ remains available; plans found after the
deadline are excluded. Set
\begin{equation}
c_i^{\mathrm{ref}}=\min_{m\in\mathcal{M}}c_i^m(T_i).
\label{eq:terminal-quality-reference}
\end{equation}
This is the best observed cost at the shared deadline, not a known optimum.
All four solvers use the same reference pool and test instances. API attempts,
other checkpoints, and plans found beyond $T_i$ do not enter this pool.

\paragraph{Quality and coverage.}
Using the cost-ratio form of IPC satisficing evaluation
\citep{taitler2024ipc,ipc2026numeric}, define
\begin{equation}
\begin{aligned}
q_i^m &=
\begin{cases}
0, & c_i^m(T_i)=+\infty,\\
1, & c_i^m(T_i)=0,\\
c_i^{\mathrm{ref}}/c_i^m(T_i), & \text{otherwise},
\end{cases}\\
Q_m &= \frac{1}{N}\sum_{i=1}^{N}q_i^m,
\qquad
S_m = \sum_{i=1}^{N}\mathbb{I}\!\left[c_i^m(T_i)<+\infty\right].
\end{aligned}
\label{eq:terminal-quality}
\end{equation}
Here $N$ is the number of test problems in the reported group, $S_m$ is the
solved count, and coverage is $S_m/N$. Costs are nonnegative; a valid zero-cost
plan receives score one. If no solver succeeds, every score for that problem
is zero. All problems receive equal weight, including those solved by only
one method; no jointly solved or matched-quality subset is selected.

The score lies in $[0,1]$. A higher $Q$ need not imply higher coverage or
lower cost on every jointly solved problem. It does not reward earlier
discovery of the same plan.

\paragraph{Reference pools in supplementary evaluations.}
Cutoff choice is separate from reference-pool choice. Ablation and repeatability
$Q$ use their own pools (Appendices~\ref{app:ablation-protocols} and
\ref{app:repeatability}); the anytime score in
Appendix~\ref{app:checkpoint-anytime} uses a two-checkpoint pool.

One interrupted scale-40 Depots TRACS--Eager run is conservatively scored as
unsolved ($Q=0$) in the full test set, despite recorded incumbents, and excluded
from paired effort and throughput comparisons. Its recorded query activity
is retained.

\subsubsection{Matched-Quality Expansion Reduction}
\label{app:matched-evaluation}

Expansion counts include ordinary and LLM-guided native expansions, excluding
inference, replay, and heuristic evaluation during reinsertion. They differ
from the trigger counters in Section~\ref{sec:triggering}, which exclude
LLM-origin rollout steps.

For each baseline--TRACS pair, let $C_i$ denote its paired expansion cutoff.
The target is the baseline's best plan cost by $C_i$. A problem is
matched if both methods reach this cost or better by $C_i$. Let
$E_{\mathrm{base},i}$ and $E_{\mathrm{TRACS},i}$ be their first-hit expansion
counts for this target. Over the $n$ matched problems, the percentage reduction is
\begin{equation}
R=100\left[1-\exp\left(\frac{1}{n}\sum_{i=1}^{n}
\log\frac{E_{\mathrm{TRACS},i}}{E_{\mathrm{base},i}}\right)\right].
\label{eq:geomean-expansion-reduction}
\end{equation}
Problems solved by only one method, or where TRACS misses the target cost by
the cutoff, do not receive an expansion ratio. They still contribute to
coverage at $C_i$; Table~\ref{tab:main-results} independently scores all
problems at $T_i$. For each confidence interval in Table~\ref{tab:expansion-results}, we
draw 2,000 nonparametric bootstrap samples of matched problems, separately for
each domain, backbone, and scale, and take the 2.5th and 97.5th percentiles.

\subsubsection{Observed Search Throughput}
\label{app:search-throughput}

We examine both Depots backbones to relate deployment speed to solver outcomes.
For a baseline--TRACS pair, define
$\rho_i=(E_i^{\mathrm{base}}/t_i^{\mathrm{base}})/
(E_i^{\mathrm{TRACS}}/t_i^{\mathrm{TRACS}})$, where $E_i$ counts native search
expansions and $t_i$ is search wall time. Table~\ref{tab:search-throughput}
reports geometric means; $\rho>1$ indicates higher baseline throughput.

Panel (a) compares the longest initial sequence of completed phases before
the first TRACS request whose phase-level bounds, outcomes, plan costs and
lengths, and expanded/evaluated/generated/reopened counts match between runs.
Each instance contributes one prefix. Minimum durations of 1 and 10 seconds
in both runs reduce sensitivity to short-run timing effects. These statistics
match recorded work, without asserting identical state-by-state traces.

Panel (b) uses complete pairs at scales 30--40, where both runs reach the
shared time limit. All quantities within each row use the same instances;
the per-instance reference costs for $Q$ remain those of
Appendix~\ref{app:terminal-quality}. The interrupted eager pair is excluded.

\begin{table}[H]
    \caption{\textbf{Depots search throughput and outcomes.}
    Arrows show baseline-to-TRACS outcomes. Higher $\rho$ favors baseline expansion
    throughput; ``B higher'' counts pairs with $\rho_i>1$.
    Panel (b)'s eager scale-40 row uses 12 complete pairs, whereas
    Table~\ref{tab:main-results} retains all 13 test instances.}
    \label{tab:search-throughput}
    \centering
    \small
    \textbf{(a) Matching search phases before the first request}\par\smallskip
    \begin{tabular}{@{}lrrrr@{}}
        \toprule
        Backbone & Min. time (s) & $n$ & B higher & $\rho$ \\
        \midrule
        Lazy & 1 & 66 & 66 & 1.32 \\
        Lazy & 10 & 24 & 24 & 1.36 \\
        Eager & 1 & 99 & 96 & 1.29 \\
        Eager & 10 & 54 & 52 & 1.34 \\
        \bottomrule
    \end{tabular}
    \par\medskip
    \textbf{(b) Full runs on difficult instances}\par\smallskip
    \begin{tabular}{@{}lrrrrr@{}}
        \toprule
        Backbone/scale & $n$ & B higher & $\rho$ & $Q$ & Solved \\
        \midrule
        Lazy/30 & 50 & 48 & 1.39 & $0.71\to0.93$ & $39\to50$ \\
        Lazy/40 & 13 & 13 & 1.32 & $0.25\to1.00$ & $4\to13$ \\
        Eager/30 & 50 & 49 & 1.30 & $0.41\to0.42$ & $48\to49$ \\
        Eager/40 & 12 & 12 & 2.08 & $0.44\to0.41$ & $12\to11$ \\
        \bottomrule
    \end{tabular}
\end{table}

Baseline throughput is higher in aggregate already before query submission.
The large lazy gains and modest eager scale-30 gain therefore accompany
lower native-search throughput; eager scale 40 still regresses.
Full-run rates also reflect different search trajectories and work per
expansion. These diagnostics support the interpretation that TRACS's gains are not driven by a hardware advantage in native search.

\subsection{Ablation Evaluation Protocols}
\label{app:ablation-protocols}

All local-model evaluations use temperature 0.7, top-$p$ 0.9, and a
16,384-token response limit. These settings apply to runtime inference and
the offline evaluations in Table~\ref{tab:ablations}(a) and (c).

\paragraph{Training checkpoints.}
Table~\ref{tab:ablations}(a) uses 319 residual problems derived from the
\textsc{Depots-Num} test set solely for inference-time evaluation: 134 Easy problems at scales
10--20 and 185 Hard problems at scales 30--40. Checkpoint step counts refer to
optimizer updates. SFT ends at 1,100 updates; DAPO-200steps is intermediate,
and DAPO (ours) is the final proposer.

Effective length follows Equation~\ref{eq:effective-length}. Goal@3 is the
fraction of problems solved in at least one of the three attempts. Length
thresholds differ across training, offline evaluation, and runtime admission:
\begin{itemize}
    \setlength{\itemsep}{2pt}
    \setlength{\parsep}{0pt}
    \item \textbf{Training reward:} a non-goal response requires
    $L_{\mathrm{eff}}\geq L_{\min}=15$ for partial credit. Goal-reaching responses
    receive $R_{\mathrm{goal}}(C)$ regardless of length.
    \item \textbf{Offline Usable@3:} the fraction of problems with at least one
    response that reaches the goal or has
    $L_{\mathrm{eff}}\geq L_{\min}^{\mathrm{eval}}=10$.
    \item \textbf{Runtime admission:} one retained action suffices for a prefix
    to be considered by the adapter; validation and native filtering follow
    Appendix~\ref{app:async-requests}.
\end{itemize}

To report mean $L_{\mathrm{eff}}$, we select one response per problem.
Goal-reaching responses take priority, with ties resolved by lower plan cost,
then fewer executed actions. If no response reaches the goal, we prefer a
usable response, then larger $L_{\mathrm{eff}}$, then greater best and final
heuristic progress, in that order. Remaining ties in either case favor fewer
cyclic actions, then the earlier attempt. The reported value averages the
selected responses' effective lengths over all problems. TO and Loop are,
respectively, the fractions of all attempt slots that time out or exhibit a
canonical state revisit. Timeouts count as failed, unusable, and zero-length;
they remain in both denominators and have no observed loop.

\paragraph{Solver-level controls.}
The four original TRACS configurations in Table~\ref{tab:ablations}(b) use the same
CPU/GPU deployment, concurrency, and wall-clock limits
(Appendix~\ref{app:paired-run-configuration}); Count Downward uses the native-baseline
deployment. Window-random selects a position within each eligible trigger
window instead of waiting for stagnation. Both the triggering and sample-count
controls use the final DAPO proposer.

The SFT-1100steps run uses seed 101, while the DAPO row uses the original run.
Their expansion reductions use configuration-specific cutoffs and 37 versus
35 baseline-matched problems, respectively, so this difference does not
directly estimate the checkpoint effect. Appendix~\ref{app:checkpoint-anytime}
instead pairs both checkpoints at seed 101.

For the Usable/call denominator,
Window-random and one-sample adaptive triggering issue 849 and 851 requests;
three-sample adaptive triggering issues 818 with SFT and 832 with DAPO.
Coverage and terminal $Q$ follow Equation~\ref{eq:terminal-quality} at the
shared wall-clock cutoffs over all 63 problems. The Count Downward row reports
its terminal coverage, independent of the pairings used for expansion
reduction. For $Q$, all rows in Table~\ref{tab:ablations}(b) share the same
per-problem reference cost: the lowest cost found by any configuration in
that panel within the wall-clock limit.

\paragraph{Asynchronous initial-only search control.}
At the start of each anytime phase, this control queues requests for the
original problem's initial state and runs native search while responses
are generated. It uses the final DAPO proposer, three samples per request,
and the same per-phase caps as adaptive querying (10 requests at scale 30
and 15 at scale 40). The seed is 101, the wall-clock limits are 1,800 and
3,600 seconds, and the batch concurrency caps are eight and four,
respectively. The expansion reduction uses 39 problems matched with Count
Downward.

\paragraph{Partial-only search control.}
This control uses the same 63 scale-30--40 problems, final DAPO proposer,
native search configuration, adaptive triggering, and three samples per
request as the unrestricted three-sample DAPO configuration. Wall-clock limits
remain 1,800 seconds at scale 30 and 3,600 seconds at scale 40, with the same
configured request budgets and batch concurrency limits. The partial-only run
uses seed 101; the unrestricted DAPO row retains the original run without an
explicit seed.

Symbolic replay checks whether a response reaches the goal from its query
state. Any such response is discarded in its entirety before trajectory-length
caps are applied, so a complete continuation cannot be admitted as a truncated
partial prefix. Discarded responses are not replaced by additional samples.
Only executable continuations confirmed not to reach the goal are retained,
subject to the usual native validation and filtering. All 432 goal-reaching
responses recorded in this run were filtered out. Usable/call counts retained
usable samples after this filter: 1,625 samples over 853 state-level requests.
Coverage uses the wall-clock cutoffs over all 63 problems, while expansion
reduction follows Appendix~\ref{app:matched-evaluation} over 40 matched
problems at the baseline--partial-only paired expansion cutoffs.

\paragraph{Proposer scale extrapolation.}
The offline evaluation in Table~\ref{tab:ablations}(c) uses three attempts
per problem and the same
effective-length calculation, response-selection rule, and timeout handling
as the checkpoint evaluation. H-best and H-end use the response selected for
mean $L_{\mathrm{eff}}$, with no separate selection for either metric. For these two rates, replay retains only the executable prefix before
the first canonical state revisit, consistent with runtime admission. Let its
states be $(s_{i,0},\ldots,s_{i,m_i})$ for problem $i$, and let $h$ be the
numeric LM-cut heuristic used by the NLM-CutPlan scorer. Over all $N=40$
problems at each scale, including those whose selected response does not meet
the offline usability threshold, we report
\[
\begin{aligned}
\text{H-best}
&=\frac{100}{N}\sum_{i=1}^{N}
\mathbb{I}\!\left[\min_{0\leq j\leq m_i}h(s_{i,j})<h(s_{i,0})\right],\\
\text{H-end}
&=\frac{100}{N}\sum_{i=1}^{N}
\mathbb{I}\!\left[h(s_{i,m_i})<h(s_{i,0})\right].
\end{aligned}
\]
An empty or unavailable executable prefix counts as no improvement.
Endpoint heuristic values worsen on 10/40 problems at scale 45 and 15/40 at
scale 50; the remaining non-improving endpoints tie their initial values.
These rates measure improvement frequency, not magnitude.

\paragraph{Full-search scale extrapolation.}
For the full-search results in Table~\ref{tab:ablations}(c), we sample 20
problems without replacement from each of the two 40-problem pools using
sampling seed 20261025. Count Downward and TRACS--Lazy run on the same
selected problems with experiment seed 101 and the native anytime search
configuration in Appendix~\ref{app:paired-run-configuration}. Both use a
3,600-second search wall-clock limit and a batch concurrency limit of six.
TRACS--Lazy uses the final DAPO proposer without further training, three
samples per request, and the scale-40 trigger settings and budget of 15
state-level requests per phase. Sampling parameters remain temperature 0.7,
top-$p$ 0.9, and a 16,384-token response limit.

Coverage and $Q$ follow Equation~\ref{eq:terminal-quality}, using the best
plan found within the search wall-clock limit. The reference cost is the
lowest cost found by either of these two configurations for the same problem
within that limit. All 20 problems at each scale enter the average, with
unsolved problems scoring zero. This reference pool is separate from those
in the main and other ablation experiments; $Q=1$ denotes the best observed
cost in this pool, not a proven optimum. These results evaluate full search
on one sampled subset and one experiment seed.

\subsection{Solution Quality and Intervention Diagnostics}
\label{app:search-diagnostics}

In Table~\ref{tab:search-diagnostics}, Cost W/T/L counts lower, equal, and
higher TRACS plan costs at the paired expansion cutoff $C_i$ relative to the baseline on
jointly solved pairs. \emph{Req./inst.} is the mean number of state-level
requests per problem, summed across its native search phases.
\emph{Usable} is the fraction of all online generations that do not time
out and yield a nonempty, executable, noncyclic prefix.
\emph{Inj./req.} is the mean number of states admitted per request after
validation and native filtering; it measures admission, not the number of
states that contribute to a discovered solution.

\begin{table}[H]
    \caption{\textbf{Solution-quality and intervention diagnostics by problem
    scale.} Cost W/T/L uses paired expansion cutoffs.
    D and Z denote \textsc{Depots-Num} and \textsc{ZenoTravel-Num}.
    Means are rounded; a displayed zero can represent a small nonzero average.}
    \label{tab:search-diagnostics}
    \centering
    \scriptsize
    \begin{minipage}[t]{0.485\textwidth}
        \centering
        {\small\textbf{Eager: NLM-CutPlan}}\par\smallskip
        \setlength{\tabcolsep}{1.7pt}
        \resizebox{\linewidth}{!}{%
        \begin{tabular}{lrrrr}
            \toprule
            Set & Cost W/T/L & Req./inst. & Usable & Inj./req. \\
            \midrule
            D-10 & 0/48/0 & 0.0 & 83.3\% & 0.00 \\
            D-20 & 2/48/0 & 14.1 & 79.5\% & 0.32 \\
            D-30 & 3/45/0 & 8.3 & 87.8\% & 1.09 \\
            D-40 & 1/9/1 & 6.7 & 92.0\% & 2.70 \\
            \midrule
            Z-10 & 0/50/0 & 0.1 & 78.6\% & 0.00 \\
            Z-20 & 0/50/0 & 14.3 & 91.1\% & 0.24 \\
            Z-30 & 2/38/0 & 8.8 & 89.6\% & 1.34 \\
            Z-40 & 2/9/1 & 7.5 & 90.9\% & 3.01 \\
            \bottomrule
        \end{tabular}
        }
    \end{minipage}\hfill
    \begin{minipage}[t]{0.485\textwidth}
        \centering
        {\small\textbf{Lazy: Count Downward}}\par\smallskip
        \setlength{\tabcolsep}{1.7pt}
        \resizebox{\linewidth}{!}{%
        \begin{tabular}{lrrrr}
            \toprule
            Set & Cost W/T/L & Req./inst. & Usable & Inj./req. \\
            \midrule
            D-10 & 0/48/0 & 0.1 & 88.9\% & 0.00 \\
            D-20 & 1/49/0 & 11.2 & 81.2\% & 2.16 \\
            D-30 & 8/23/6 & 11.7 & 78.7\% & 11.52 \\
            D-40 & 3/1/0 & 18.9 & 84.4\% & 13.23 \\
            \midrule
            Z-10 & 0/50/0 & 0.0 & 82.6\% & 0.00 \\
            Z-20 & 0/50/0 & 12.0 & 79.6\% & 2.11 \\
            Z-30 & 6/26/3 & 11.4 & 89.0\% & 10.98 \\
            Z-40 & 2/2/1 & 20.0 & 87.1\% & 12.40 \\
            \bottomrule
        \end{tabular}
        }
    \end{minipage}
\end{table}

Usable generations do not necessarily survive native filtering, as the low
eager admission rates illustrate. The cost-loss entries also show that quality
gains are not uniform across instances.

\subsection{Hard-Instance Repeatability Check}
\label{app:repeatability}

We reran TRACS--Lazy on the same \textsc{Depots-Num} test problems at scales 30
and 40, using the same proposer checkpoint and configured runtime settings but
explicit experiment seeds 101 and 202. The original run had no explicit seed.
Each run is paired with the same completed Count Downward baseline.

Terminal $Q$ uses Equation~\ref{eq:terminal-quality}. Its reference cost is the
lowest cost found before the wall-clock cutoff
by the baseline or any of the three TRACS runs. Baseline $Q$ is therefore
identical across comparisons. All problems receive equal weight within each
scale and in the 63-problem aggregate.

\begin{table}[H]
    \caption{\textbf{Targeted \textsc{Depots-Num} Lazy reruns.} Coverage and $Q$
    show baseline $\to$ TRACS. Coverage and reduction use paired expansion
    cutoffs; $Q$ uses wall-clock cutoffs and a different reference pool from
    Table~\ref{tab:main-results}. Reduction is the geometric mean
    expansion reduction (\%); $n$ counts matched-quality problems.}
    \label{tab:lazy-repeatability}
    \centering
    \small
    \setlength{\tabcolsep}{5pt}
    \begin{tabular}{@{}llcccc@{}}
        \toprule
        Scale & TRACS run & Coverage & $Q$ & Reduction (\%) & $n$ \\
        \midrule
        30 & Original & 37/50 $\to$ 50/50 & 0.70 $\to$ 0.89 & 27.05 & 31 \\
           & Seed 101 & 37/50 $\to$ 50/50 & 0.70 $\to$ 0.96 & 30.52 & 32 \\
           & Seed 202 & 35/50 $\to$ 50/50 & 0.70 $\to$ 0.90 & 11.97 & 30 \\
        \midrule
        40 & Original & 4/13 $\to$ 13/13 & 0.25 $\to$ 0.91 & 25.13 & 4 \\
           & Seed 101 & 4/13 $\to$ 13/13 & 0.25 $\to$ 0.84 & 7.15 & 3 \\
           & Seed 202 & 4/13 $\to$ 13/13 & 0.25 $\to$ 0.79 & 20.30 & 3 \\
        \bottomrule
    \end{tabular}
\end{table}

All three TRACS runs retain full coverage and exceed the baseline's $Q$ at
both scales. Across all 63 problems, their aggregate $Q$ ranges from 0.88
to 0.94, compared with 0.61 for the baseline. Matched-quality expansion
reduction also remains positive in every run, although its magnitude varies.
These are reruns on a fixed test set, not an independent dataset replication;
the scale-40 expansion reduction rests on only three or four matched problems.

\subsection{SFT--DAPO Anytime Comparison}
\label{app:checkpoint-anytime}

We compare SFT-1100steps with the final DAPO proposer on all
63 \textsc{Depots-Num} problems at scales 30--40. The SFT run uses seed 101,
and we pair it with the DAPO seed-101 run from
Appendix~\ref{app:repeatability}, keeping the search, triggering, sampling, and
request-budget settings fixed. Both checkpoints solve all 63 problems within
their paired expansion cutoffs.

\paragraph{Metric.}
For this checkpoint pair, let $C_i$ denote the paired expansion cutoff
(Appendix~\ref{app:evaluation-protocols}), and let $c_i^m(e)$ be the best plan cost
found by checkpoint
$m\in\{\mathrm{SFT},\mathrm{DAPO}\}$ after $e$ expansions. Set
$c_i^{\mathrm{ref}}=\min_m c_i^m(C_i)$, a shared reference cost rather than a
known optimum. Following the cost-ratio quality score used in IPC satisficing
evaluation~\citep{taitler2024ipc}, define
\begin{equation}
\begin{aligned}
q_i^m(e) &=
\begin{cases}
0, & \text{if no plan has been found by }e,\\
c_i^{\mathrm{ref}}/c_i^m(e), & \text{otherwise},
\end{cases}\\
A_i^m &= \frac{1}{C_i}\int_0^{C_i}q_i^m(e)\,de.
\end{aligned}
\label{eq:checkpoint-anytime}
\end{equation}
We compute this additional anytime measure exactly from the stepwise
incumbent logs and average $A_i^m$ equally over all problems, without selecting
a matched-quality subset or an intermediate budget. It lies in $[0,1]$ and
represents expected normalized quality at a uniformly chosen expansion count
in $[0,C_i]$, rewarding earlier solving and cost improvement.

\begin{table}[H]
    \caption{\textbf{Paired seed-101 anytime quality.}
    Scores average quality over paired expansion intervals; higher is better.
    $\Delta$ is the mean paired difference, DAPO minus SFT. The aggregate gives
    each of the 63 problems equal weight.}
    \label{tab:checkpoint-anytime}
    \centering
    \small
    \setlength{\tabcolsep}{8pt}
    \begin{tabular}{@{}lrrrr@{}}
        \toprule
        Scale & Problems & SFT-1100steps & DAPO & $\Delta$ \\
        \midrule
        30 & 50 & 0.7910 & 0.8228 & +0.0318 \\
        40 & 13 & 0.7601 & 0.7889 & +0.0288 \\
        \midrule
        All & 63 & 0.7846 & 0.8158 & +0.0312 \\
        \bottomrule
    \end{tabular}
\end{table}

\paragraph{Results and scope.}
DAPO improves mean anytime quality by 4.0\% relative to SFT, computed from
unrounded scores. It has a higher score on 28 problems, ties on 16, and has a
lower score on 19.

This is an exploratory analysis of one paired seed. A paired percentile
bootstrap with 10,000 instance resamples (resampling seed 101) gives a nominal
95\% interval of $[0.0061,0.0573]$ for the mean score difference. This interval
describes variation across the tested problems, does not account for the
exploratory choice of metric, and does not estimate variation across training
or search seeds. The result supports additional anytime utility in this run,
rather than establishing a consistent advantage across seeds.

\par
\Needspace{14\baselineskip}
\section{Conditional Completeness and End-to-End Plan Generation}
\label{app:completeness-comparison}

We make explicit the state-space and search assumptions behind Property~2 in
Section~\ref{sec:completeness}, then compare the resulting preservation guarantee
with repeated end-to-end plan generation.

\subsection{Scope of the Completeness Guarantee}
\label{app:completeness-scope}

\paragraph{Finite search states.}
Property~2 requires finitely many native search states, not merely finitely many
objects. The state identity in Appendix~\ref{app:state-identity} excludes
objective-only accumulators without changing feasibility. In the evaluated
\textsc{Depots-Num} tasks, object configurations are finite and vehicle loads
are sums of fixed object weights. In our \textsc{ZenoTravel-Num} instances,
locations and onboard counts are bounded, and fuel takes bounded integer values
under the consumption and refueling rules. These properties give finite native
search-state sets for our instances; they need not hold in general numeric
planning.

\paragraph{Search phases covered.}
Property~2 also requires native duplicate handling and pruning to preserve
solution reachability under reordered expansion. With a finite cost bound, a
cheaper path to an expanded state can bring previously pruned continuations
within the bound. These must still be explored, for example by reopening and
re-expanding the state; updating its parent pointer alone is insufficient.
Our eager schedule does not reopen Closed states
(Table~\ref{tab:backbone-configurations}), so Property~2 does not establish
completeness of its later cost-bounded improvement phases.

\subsection{Comparison with Repeated Plan Generation}

Let $\Pi^*(\mathcal{P})$ be the valid plans for a solvable problem and let
$S_i=\{\pi_i\in\Pi^*(\mathcal{P})\}$ denote success on retry $i$. The cumulative
success probability is
\begin{equation}
q_N(\mathcal{P})=\Pr\!\left[\bigcup_{i=1}^{N}S_i\right]
\uparrow q_\infty(\mathcal{P})\leq 1.
\label{eq:e2e-retries}
\end{equation}
Table~\ref{tab:main-results} reports Pass@1 and Pass@3 as solved-problem
counts. Dividing each by the corresponding test-set size gives an empirical
estimate of the average $q_1(\mathcal{P})$ or $q_3(\mathcal{P})$ across
those problems, rather than a completeness guarantee for every solvable
problem.
Without assumptions on the retry distribution, even $\Pr[S_i]>0$ for every $i$
does not imply $q_\infty=1$. For example, retries may share a failure mode: if
$S_1=S_2=\cdots=S$ and $\Pr[S]=p\in(0,1)$, then $q_N=p$ for every $N$.
For i.i.d. retries with a fixed per-instance success probability
$p=p(\mathcal{P})>0$, the familiar $q_N=1-(1-p)^N\to1$ does hold. This is an
asymptotic probabilistic guarantee, whereas
Equation~\ref{eq:response-independent-completeness} holds for every response
sequence under the assumptions of Property~2.

Validation certifies a returned plan but does not ensure eventual generation
of one. Property~2 preserves native completeness even when every LLM proposal
is unhelpful.

\end{document}